\documentclass[10pt,twocolumn,letterpaper]{article}

\usepackage{cvpr}              

\definecolor{cvprblue}{rgb}{0.21,0.49,0.74}
\usepackage[pagebackref,breaklinks,colorlinks,allcolors=cvprblue]{hyperref}
\usepackage{cuted,microtype,newtxtext,inconsolata}
\usepackage{adjustbox,colortbl,pifont}
\AtEndPreamble{
  \crefname{figure}{Figure}{Figures}\Crefname{figure}{Figure}{Figures}
  \crefname{table}{Table}{Tables}\Crefname{table}{Table}{Tables}
  \crefname{section}{Section}{Sections}\Crefname{section}{Section}{Sections}
  \crefname{subsection}{Section}{Sections}\Crefname{subsection}{Section}{Sections}
  \crefname{subsubsection}{Section}{Sections}\Crefname{subsubsection}{Section}{Sections}
  \crefname{appendix}{Appendix}{Appendices}\Crefname{appendix}{Appendix}{Appendices}
  \crefname{subappendix}{Appendix}{Appendices}\Crefname{subappendix}{Appendix}{Appendices}
}
\newcommand{\cmark}{\ding{51}}
\newcommand{\xmark}{\ding{55}}
\newcommand{\pmark}{\textcolor{black!35}{\ding{51}}}
\newcommand{\method}{Augur\xspace}
\newcommand{\dataset}{ChainReaction-52K\xspace}
\newcommand{\qualipanel}[2][0.985]{%
  \includegraphics[page=#2,width=#1\textwidth]{figures/fig_qualitative_panels.pdf}%
}

\definecolor{TableSectionBg}{RGB}{240,242,245}
\title{Motion Planning Before Pixel Synthesis in Image-to-Video Generation}
\author{Qingran Cai \qquad Huaiyu Wu \qquad Shaobo Cui\thanks{Corresponding author.}\\[2pt]
DeepDelta Lab, School of Artificial Intelligence, Shanghai Jiao Tong University\\
Shanghai, China\\[4pt]
{\small
\href{https://github.com/SJTU-DeepDeltaLab/Augur}{\raisebox{-0.23ex}{\includegraphics[height=1.9ex]{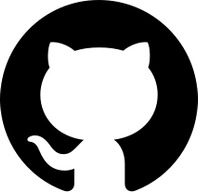}}\hspace{0.34em}Code}%
\quad
\href{https://huggingface.co/datasets/deepdeltalab/ChainReaction-52K}{\raisebox{-0.23ex}{\includegraphics[height=1.9ex]{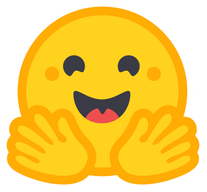}}\hspace{0.34em}Dataset}%
\enspace\textperiodcentered\enspace
\href{https://huggingface.co/deepdeltalab/Augur}{Model Weights}}}
\hypersetup{pdftitle={Motion Planning Before Pixel Synthesis in Image-to-Video Generation},
            pdfauthor={Qingran Cai, Huaiyu Wu, Shaobo Cui}}
\begin{document}
\maketitle
\begin{abstract}
Video diffusion models can render strikingly realistic collisions yet send objects flying, make them vanish, or stop a collision chain early.
Existing methods guide denoising with physical supervision or supply external motion controls.
We identify \textbf{motion-state leakage} as a shortcut in standard diffusion training, which couples motion reasoning with pixel synthesis. At most noise levels, noisy target frames reveal which objects move, allowing the denoiser to recover part of the collision outcome without inferring it from the initial scene.
Motivated by this finding, we present \textbf{\method}, an image-to-video model that \textbf{plans motion before it paints the pixels}.
Given the first frame and prompt, a physicist pass groups pixels into objects and predicts their motion, and a painter pass of the same model renders the video along that plan.
To supply object-level physics supervision at scale and evaluate collisions beyond visual fidelity, we introduce \textbf{\dataset}, with 52K videos of 13.7K simulated scenes spanning 420 mechanisms.
Within the same mechanism, a small change in release height can determine whether a ball reaches the next object.
Per-object 3D trajectories supervise the plan and let us score which objects move and in what direction.
On held-out scenes, \method achieves 18\% to 54\% higher direction-aware balanced accuracy than four physics-aware methods and standard fine-tuning. It scores 83.2\% on Cosmos3-Edge and 84.7\% on Wan2.2-TI2V-5B while maintaining comparable visual quality.
\end{abstract}

\begin{figure}[t]
  \centering
  \includegraphics[width=\columnwidth]{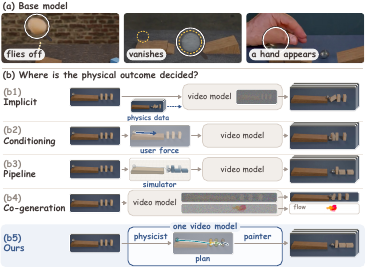}
  \caption{\textbf{Physical failures and approaches to motion prediction.}
  (a)~Given the first frame, the base video model lets a ball fly off, makes objects vanish or brings in a hand to move them.
  (b)~Blue marks explicit physical inputs or plans.
  (b1)~Implicit methods~\cite{wang2025wisa,zhang2025videorepa,ji2025physmaster} infer the outcome during denoising;
  (b2)~conditioning methods~\cite{gillman2025force,gillman2026goal} take it, or its cause, from the user and (b3)~pipeline methods~\cite{liu2024physgen,wang2025physctrl} from a simulator, both outside the video model;
  (b4)~co-generation methods~\cite{chefer2025videojam,shen2026phantom} generate auxiliary motion signals alongside the video;
  (b5)~\method writes an object-level plan with a physicist pass and paints along it, within one video model.
  Examples share one input frame; (b3) illustrates simulated trajectories and (b4) overlays flow computed from a generated video.
  }
  \label{fig:teaser}
\end{figure}

\section{Introduction}
\label{sec:intro}

Video diffusion models trained on web-scale data now synthesize clips that are sharp, temporally smooth and rich in motion~\cite{brooks2024video,wan2025wan,kong2024hunyuanvideo,nvidia2025cosmos}, and they are increasingly discussed as general-purpose world simulators~\cite{brooks2024video,nvidia2025cosmos}.
Their progress has been driven, and measured, largely by how videos look~\cite{unterthiner2018accurate,huang2023vbench}, which says little about whether the right things happen in them.

Benchmarks that probe physics find that video models often let objects pass through one another, move without cause or stop without reason, and appear or vanish~\cite{motamed2025generative,bansal2024videophy,bansal2025videophy,meng2024world,tragoudaras2025newtonian,li2025worldmodelbench} (\cref{fig:teaser}(a)), and that visual quality is a poor proxy for physical correctness~\cite{motamed2025generative,li2025worldmodelbench}.
These failures are most pronounced when a model must predict from a single frame how objects will respond to contact~\cite{bansal2024videophy,nvidia2025cosmos,tragoudaras2025newtonian}.
Errors in that prediction can propagate, particularly in rigid-body collisions, where an object sent in the wrong direction may miss the next object entirely.
Shown the first frame of a scene, such as a steel ball at the top of a ramp with three wooden blocks at its foot, a model should predict which objects will move, what they will hit and where everything will come to rest.
Why do models that render so convincingly get collisions wrong?
Predicting a collision requires inferring how contact changes each object's motion, which visual realism alone does not ensure.
We therefore examine when and from what information motion is determined during generation.
In video diffusion models, coarse motion is established in the first, noisiest denoising steps~\cite{li2026video,han2026physics}, mainly from the first frame and prompt.
In standard training, motion prediction is entangled with appearance synthesis: the noisy target can supply motion-state cues, and moving objects occupy a small part of the frame.
The objective does not separately require a motion prediction from the first frame alone.

A video model can infer motion implicitly as it generates frames or first produce an explicit plan for how individual objects will move.
Prior approaches differ in where this motion information comes from (\cref{fig:teaser}(b)).
Implicit approaches guide denoising with physics-rich data~\cite{li2025pisa,wang2025wisa}, feature alignment~\cite{zhang2025videorepa,zhang2026physisforcing,xiong2026physalign}, physics modules~\cite{wang2025prophy,ji2025physmaster} or rewards~\cite{li2025pisa,le2025about}. The model determines motion as it synthesizes the video.
Conditioning approaches take forces, trajectories or physical parameters from the user~\cite{geng2024motion,gillman2025force,gillman2026goal,li2026explicit}, who can specify either the cause of motion or the intended motion itself.
Pipeline approaches compute motion outside the video model using simulators, dynamics models or language-model planners~\cite{liu2024physgen,zhang2024physdreamer,wang2025physctrl,yuan2025newtongen,xue2024phyt2v,wang2026chain}. They often rely on reconstructed scenes and estimated physical properties, and the generated video can deviate from the resulting plan~\cite{wang2025physctrl}.
Co-generation approaches predict optical flow, depth or learned features before or alongside the video~\cite{chefer2025videojam,shen2026phantom,xu2026motion}. These signals describe motion or geometry at the pixel level and need not specify how individual objects will move.
Even with additional physical supervision, a denoiser has access to another source of motion information during training. At most noise levels, the noisy target frames themselves still reveal which objects move. We call this phenomenon \textbf{motion-state leakage}.

Motion-state leakage highlights a gap between recognizing a collision outcome in the target frames and anticipating it from the initial scene. Motivated by this insight, we introduce \textbf{\method}, an image-to-video diffusion model that treats motion prediction as an explicit planning task.
\method uses the same video model first as a physicist for \textbf{explicit motion planning} and then as a painter for video synthesis (\cref{fig:teaser}(b5)).
The physicist reads the first frame and prompt, softly groups pixels into objects without category labels or a predefined object count and predicts image-plane displacement and depth change.
The painter renders the video from a transport map that carries first-frame appearance along the plan.
Both passes share frozen weights and are trained in one run, the physicist on simulated trajectories and the painter on maps rendered from them.
The plan can be inspected before any frame is generated.

Learning collision outcomes calls for object-level supervision at scale and for interactions whose results change with the initial conditions.
Existing resources include small collections of real-world experiments~\cite{motamed2025generative,tragoudaras2025newtonian}, simulations confined to a narrow range of physical interactions~\cite{kang2024far,li2025pisa,jain2026rigidbench}, and video datasets whose annotations describe physical events without providing 3D trajectories for individual objects~\cite{wang2025wisa}.
To supply a benchmark with per-object 3D ground truth and a large training set with the same supervision, we introduce \textbf{\dataset}, which spans a wide range of rigid-body collision mechanisms.
Its 52K photorealistic videos~\cite{genesis2024,blender2024} show 13.7K simulated scenes spanning 420 mechanisms, viewed from multiple angles.
Small changes to the initial conditions can determine whether one object reaches the next. The per-object trajectories supervise motion prediction during training and let us evaluate which objects move and in what direction on held-out scenes.
In summary, our contributions are as follows:
\begin{itemize}
    \item We identify \emph{motion-state leakage} in video diffusion training. Across most noise levels, a simple comparison of the noisy target latents with the first frame distinguishes moving from resting objects, revealing part of the collision outcome to the denoiser.
    \item We propose \method, an image-to-video diffusion model for rigid-body collisions in which one video model first infers an explicit, object-level motion plan from the first frame and the prompt and then renders the video along it, with no inputs beyond those of standard image-to-video generation.
    \item We introduce \dataset, a comprehensive dataset of 52K videos of 13.7K simulated scenes seen from many viewpoints, covering 420 rigid-body mechanisms with per-object 3D ground truth, together with a benchmark that scores each object's motion state and displacement direction against the simulation.
    \item Extensive experiments on held-out scenes demonstrate that \method substantially improves per-object collision-outcome accuracy over standard fine-tuning and physics-aware baselines while preserving visual quality.
\end{itemize}

\section{Related Work}
\label{sec:related}

\paragraph{Physics within the video model.}
Most physics-aware methods improve the video model itself.
WISA~\cite{wang2025wisa} and PISA~\cite{li2025pisa} fine-tune the model on collected or simulated videos of physical phenomena.
VideoREPA~\cite{zhang2025videorepa} aligns the relations among its features with those of a self-supervised video encoder, PhysisForcing~\cite{zhang2026physisforcing} additionally supervises them with point trajectories and PhysAlign~\cite{xiong2026physalign} with depth.
ProPhy~\cite{wang2025prophy} and PhysMaster~\cite{ji2025physmaster} add dedicated physics modules, while PISA, NewtonRewards~\cite{le2025about} and PhysRVG~\cite{zhang2026physrvg} post-train the model with physics-based rewards.
At inference, the first denoising steps, in which the coarse motion of a video is committed~\cite{chefer2025videojam,li2026video,han2026physics}, can also be modified directly~\cite{li2026video,han2026physics}.
These methods infer motion during denoising.
Co-generation methods produce an auxiliary signal together with the pixels: optical flow in VideoJAM~\cite{chefer2025videojam}, self-supervised video features in Phantom~\cite{shen2026phantom} and fluid velocity fields in FluidGen~\cite{zheng2026fluidgen}.
Motion Forcing~\cite{xu2026motion} and X-WAM~\cite{guo2026xwam} produce theirs ahead of the pixels: a depth video expanded from user-given point trajectories, and the actions of a robot, respectively.
These signals are dense maps or the robot's own actions rather than the motion of each object in the scene, which is still generated with the video or supplied by the user.
Unified models such as Cosmos~3~\cite{nvidia2026cosmos3} combine trajectory reasoning and generation, whereas \method predicts the image and depth motion of each object from the first frame, supervised by simulated trajectories.

\paragraph{Physics from outside the video model.}
The motion, or its cause, can also be supplied by the user or by separately built components.
Conditioning methods add physical inputs to the video model.
Motion Prompting~\cite{geng2024motion} and Goal Force~\cite{gillman2026goal} condition on point trajectories and goal forces, which specify what should happen, whereas Force Prompting~\cite{gillman2025force}, PhysStream~\cite{chen2026physstream} and Li~\etal~\cite{li2026explicit} condition on forces, velocity changes and physical parameters, which specify only the cause or the properties involved and leave the consequences to be inferred implicitly.
Pipeline methods compute the motion before rendering it.
PhysGen~\cite{liu2024physgen} simulates rigid-body motion in the image plane from estimated shapes and properties, PhysDreamer~\cite{zhang2024physdreamer} simulates 3D objects with material properties distilled from a video model and PhysGen3D~\cite{chen2025physgen3d}, WonderPlay~\cite{li2025wonderplay} and RealWonder~\cite{liu2026realwonder} simulate 3D scenes reconstructed from a single image under user-specified actions.
PhysCtrl~\cite{wang2025physctrl} and NewtonGen~\cite{yuan2025newtongen} replace the simulator with separately trained dynamics models, and PhiZero~\cite{shang2026phizero} reasons in a learned, discrete physical language with a separate model.
LVD~\cite{lian2023llm}, GPT4Motion~\cite{lv2023gpt4motion}, PhyT2V~\cite{xue2024phyt2v} and CoECT~\cite{wang2026chain} let language models plan box layouts, simulation scripts, refined prompts and chains of events, respectively.
MotiMotion~\cite{lee2026motimotion} starts from a user-specified trajectory and uses a vision-language model to predict the secondary motion it induces.
MoPlan~\cite{yang2026moplan} infers the trajectories themselves from the first frame and text prompt. Its motion predictor uses automatically extracted instance masks to estimate each object's 2D displacement in first-frame coordinates, keeping camera motion out of the plan.
The resulting motion can guide rendering through conditioning~\cite{wang2025physctrl}, noise warping~\cite{burgert2025go,liu2026realwonder} or a noisy video draft~\cite{meng2021sdedit,liu2024physgen}.
Such pipelines make the motion explicit, but it is computed by components built separately from the video model, and the video does not always follow it~\cite{wang2025physctrl}.
\method also hands its plan to the painter as a condition, but the plan is inferred by the video model itself from the first frame and the prompt, and both roles are trained together.

\begingroup
\linespread{0.962}\selectfont
\setlength{\textfloatsep}{9pt plus 2pt minus 2pt}
\setlength{\dbltextfloatsep}{9pt plus 2pt minus 2pt}
\section{\dataset}
\label{sec:dataset}

\begin{figure}[htbp]
  \centering
  \includegraphics[width=\linewidth]{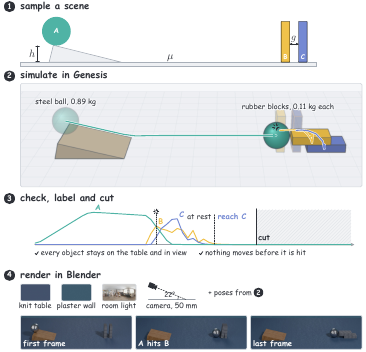}
  \caption{\textbf{How a \dataset video is made.}
  (1) One of the 420 scene programs samples its parameters, here the release height $h$ of ball A, the gap $g$ between blocks B and C and the table's rolling friction coefficient $\mu$.
  (2) Genesis simulates the rigid-body motion, with masses set by the materials; faint and solid shapes are the start and end poses, lines are the paths of the object centers and the burst marks the first contact.
  (3) From the speeds of the objects, we check the rollout, label its outcome (here, the chain reaches C) and cut the clip shortly after all objects come to rest.
  (4) Blender renders the simulated poses of the kept frames from several viewpoints, with a sampled table, wall and lighting.}
  \label{fig:data}
\end{figure}

\begin{table}[htbp]
  \centering
  \footnotesize
  \setlength{\tabcolsep}{2.1pt}
  \begin{adjustbox}{max width=\linewidth}
  \begin{tabular}{l l r cccccc}
    \toprule
    Dataset & Source & Videos & Train & I2V & Coll. & 3D & MV & Obj. \\
    \midrule
    WISA-32K~\cite{wang2025wisa} & Real & 32K & \cmark & \xmark & \pmark & \xmark & \xmark & \xmark \\
    Physics-IQ~\cite{motamed2025generative} & Real & 396 & \xmark & \cmark & \pmark & \xmark & \cmark & \xmark \\
    Morpheus~\cite{tragoudaras2025newtonian} & Real & 130 & \xmark & \cmark & \pmark & \xmark & \xmark & \pmark \\
    PISA~\cite{li2025pisa} & Mixed & 361$^\dagger$ & \cmark & \cmark & \pmark & \xmark & \xmark & \pmark \\
    Kang \etal~\cite{kang2024far} & 2D sim. & 3M & \cmark & \cmark & \pmark & \xmark & \xmark & \cmark \\
    RigidBench~\cite{jain2026rigidbench} & Sim. & 5.1K & \cmark & \cmark & \cmark & \cmark & \xmark & \cmark \\
    \rowcolor{TableSectionBg}
    \textbf{\dataset} & Sim. & 52K & \cmark & \cmark & \cmark & \cmark & \cmark & \cmark \\
    \bottomrule
  \end{tabular}
  \end{adjustbox}
  \caption{\textbf{Comparison with physics video datasets.}
  Train: training videos; I2V: generation starts from given frames; Coll.: centered on multi-object collisions; 3D: per-object 3D ground truth; MV: multi-view scenes; Obj.: per-object evaluation; gray: partial.
  $^\dagger$Real test videos only.}
  \label{tab:datasets}
\end{table}

\paragraph{Dataset motivation.}
Learning to predict collision outcomes requires examples of how they vary across scenes. Evaluating those predictions requires knowing which objects moved and in which direction.
The datasets in \cref{tab:datasets} meet these needs only in part.
Physics-IQ~\cite{motamed2025generative} and Morpheus~\cite{tragoudaras2025newtonian} contain 396 and 130 recorded videos, respectively, without per-object 3D ground truth. WISA-32K~\cite{wang2025wisa} provides a larger collection for text-to-video generation, with descriptions of physical events but no object trajectories.
Simulated datasets cover settings such as 2D shapes~\cite{kang2024far} and object drops~\cite{li2025pisa}. RigidBench~\cite{jain2026rigidbench} provides 3D trajectories across five tasks, with 5,000 training clips, 100 evaluation clips and one view per rollout.

We therefore built \dataset to pair diverse collisions with per-object 3D ground truth at scale. Simulating 420 collision mechanisms yields 52K videos, about ten times as many as RigidBench.
Training the motion planner requires the object identity, depth and future motion of each cell in the first frame. In uninstrumented footage, these labels would depend on segmentation and tracking~\cite{ravi2024sam2,karaev2024cotracker}, depth estimation~\cite{yang2024depthv2,hu2024depthcrafter} and camera pose estimation~\cite{li2025megasam}. Errors near contacts could affect both training and evaluation.
Each simulation rollout supplies these training labels directly, and its object trajectories provide a reference for scoring motion state and displacement direction on held-out scenes.

\paragraph{Videos and benchmark.}
The 51,812 videos show 13,709 scenes simulated with Genesis~\cite{genesis2024} and rendered with Blender Cycles~\cite{blender2024}.
The 420 mechanisms are parametric scene programs, from collisions and pendulums to hinged gates and chains, with one to four moving objects per video (\cref{fig:data}; \cref{fig:examples} in \cref{sec:supp_data}).
Each scene is rendered from one or more cameras of a per-mechanism pool spanning azimuth, elevation and focal length.
Almost every training scene also has an off-center view in a furnished room with stationary everyday objects.
A view is kept only if every object stays visible throughout the clip.
Every video comes with per-object 3D trajectories, contacts, depth and camera parameters, and with a short text prompt that names the released objects but contains no numbers or words about the result.
Each table material has one rolling friction and each object material one density, so appearance indicates these properties; outcomes can still hinge on differences of a few pixels, and seven mechanisms vary a property without a visible cue (\cref{sec:supp_data}).

For training and evaluation, we keep all views of a scene in the same split.
We use 43,487 videos for training after retaining at most 30 training scenes per mechanism.
We construct a 514-video benchmark for collision-outcome evaluation, with one non-canonical view per held-out scene across 368 mechanisms.
Each benchmark example provides a first frame and a text prompt.
For object-level evaluation, we exclude 582 initially released objects and eight additional objects flagged as self-starting in the simulation reference.
Of the 726 scored objects, 429 move in simulation and have a reference displacement direction, and 297 remain at rest.

\section{Augur Model}
\label{sec:method}

\begin{figure*}[tbp]
  \centering
  \includegraphics[width=\textwidth]{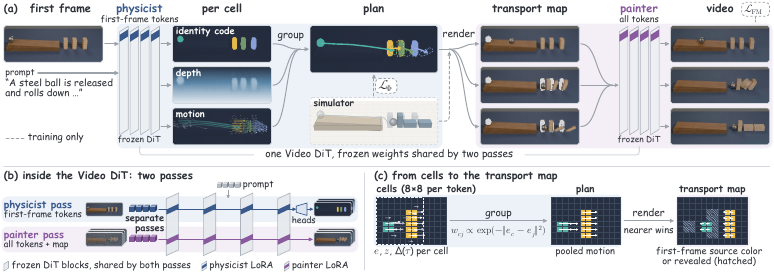}
  \caption{\textbf{Overview of \method.}
  (a)~One frozen video diffusion transformer (DiT) plays physicist (blue) and painter (purple) in two passes with separate low-rank adapters (LoRAs).
  From the first frame and the prompt, the physicist predicts the motion of every cell and groups the cells into an object-level plan, which a renderer without learned parameters turns into a transport map that guides the painter as it denoises the video.
  Dashed parts are used only in training, where the simulator supervises the physicist ($\mathcal{L}_{\Phi}$) and provides the maps on which the painter learns by flow matching ($\mathcal{L}_{\text{FM}}$).
  (b)~Both passes run through the same frozen blocks with their own LoRAs: the physicist pass reads only the first-frame tokens and the prompt, and heads decode its last layer; the painter pass reads all tokens and the map and outputs the video. The passes exchange only the plan.
  (c)~Each cell predicts an identity code $e$, a depth $z$ and a motion $\Delta(\tau)$; cells with similar codes pool their motions (weights $w_{cj}$) into the plan, and rendering moves each cell along the plan, keeping the frontmost one where several land, so each map location holds the first-frame color of its source or is marked revealed (hatched).}
  \label{fig:method}
\end{figure*}
The object trajectories in \dataset let us supervise explicit motion planning separately from video synthesis.
During training, motion-state leakage can tell a denoiser which objects move in the noisy target frames.
We therefore use the trajectories as prediction targets and give the planner only the first frame $I$ and prompt $y$, so it must anticipate object motion from the initial scene.
Since pretrained generators also support depth estimation~\cite{ke2024repurposing,hu2024depthcrafter}, generalist vision~\cite{gabeur2026image} and zero-shot reasoning~\cite{wiedemer2025video}, we adapt the video generator itself for this task.
Its \textbf{physicist} pass predicts an object-level motion plan, a fixed renderer converts the plan into a transport map, and its \textbf{painter} pass uses the map to generate the video (\cref{fig:method}(a)).
We write the generator as a composition of three steps,
\begin{equation}
  \mathcal{P} = \Phi(I, y), \quad
  \mathbf{m} = \mathcal{R}(\mathcal{P}, I), \quad
  \mathbf{x} \sim \Psi(\cdot \mid I, y, \mathbf{m}),
  \label{eq:factor}
\end{equation}
in which the physicist $\Phi$ infers an object-level plan $\mathcal{P}$, a renderer $\mathcal{R}$ without learned parameters converts it into a transport map $\mathbf{m}$ and the painter $\Psi$ samples the video latent $\mathbf{x}$ conditioned on this map.
$\Phi$ and $\Psi$ are two passes of one pretrained video diffusion transformer (DiT).
\Cref{sec:prelim,sec:roles,sec:physicist,sec:painter,sec:training} describe the model and its training. \Cref{tab:notation} summarizes the notation used throughout the paper.

\subsection{Preliminaries}
\label{sec:prelim}

We build on a latent video DiT for image-to-video generation~\cite{wan2025wan,nvidia2026cosmos3}.
A video is encoded into latent frames $\mathbf{x} = (\mathbf{x}^0, \mathbf{x}^{1:F})$, with clean first-frame latent $\mathbf{x}^0$ and $F$ future latent frames $\mathbf{x}^{1:F}$, each covering four video frames.
Following flow matching~\cite{lipman2023flow,liu2023flow}, the later frames are corrupted as $\mathbf{x}^{1:F}_t = (1-t)\,\mathbf{x}^{1:F} + t\,\boldsymbol{\epsilon}$ with standard Gaussian noise $\boldsymbol{\epsilon}\sim\mathcal{N}(\mathbf{0},\mathbf{I})$ and noise level $t\in[0,1]$. The denoiser $f$ predicts the flow velocity with loss $\mathcal{L}_{\text{FM}}$:
\begin{equation}
  \mathcal{L}_{\text{FM}} = \mathbb{E}_{\mathbf{x}, y, t, \boldsymbol{\epsilon}} \big\| f(\mathbf{x}^0, \mathbf{x}^{1:F}_t, t, y) - (\boldsymbol{\epsilon} - \mathbf{x}^{1:F}) \big\|_2^2 .
  \label{eq:fm}
\end{equation}
Patchifying $\mathbf{x}^0$ gives the \emph{first-frame tokens} $\mathcal{T}_0$ and patchifying $\mathbf{x}^{1:F}_t$ gives the \emph{video tokens} $\mathcal{T}_v$; each token covers $32\times32$ pixels of its frames.

\subsection{Physicist and painter: two passes}
\label{sec:roles}

\method uses one pretrained video diffusion transformer (DiT) twice: first to predict how objects will move, then to generate a video from that prediction (\cref{fig:method}(b)).
The \textbf{physicist} sees the clean first-frame tokens $\mathcal{T}_0$, which encode the input image $I$, and the text prompt $y$.
From its final-layer features, it predicts a motion plan for the objects in $I$ (\cref{sec:physicist}).
A fixed renderer converts the plan and the first frame into a transport map that shows where first-frame content is expected to appear over time (\cref{sec:painter}).
The \textbf{painter} then runs the usual image-to-video denoising pass.
It receives $\mathcal{T}_0$, the prompt, and the noisy video tokens $\mathcal{T}_v$ for the future frames.
The transport map enters through $\mathcal{T}_v$, leaving the base model's attention mask unchanged.

The two passes share the frozen DiT weights and use separate low-rank adapters (LoRAs)~\cite{hu2022lora}.
For an adapted projection with pretrained weight matrix $W$, the active role $r$ determines the transformation of an input feature $\mathbf{h}$ into an output feature $\mathbf{h}'$:
\begin{equation}
  \mathbf{h}' = \big(W + B_r A_r\big)\,\mathbf{h}, \qquad r \in \{\text{phys}, \text{paint}\}.
  \label{eq:lora}
\end{equation}
Here $A_r$ and $B_r$ are the trainable matrices for that role.
We use a LoRA rank of 64 for the attention and feed-forward projections specified for each backbone in \cref{sec:supp_setup}.
The physicist adapter operates on first-frame tokens alone; the painter adapter operates on both first-frame and video tokens.

This separation keeps the plan a function of $I$ and $y$ alone: the physicist must anticipate motion without access to noisy future frames that could reveal the outcome.
At inference, it predicts the plan once, and the painter uses the resulting map at every denoising step.
The two roles share no trainable parameters.
During training, simulation supervises the physicist adapter and its prediction heads, while the flow-matching loss trains the painter adapter and map embedding using maps derived from simulated motion (\cref{sec:training}).
The painter's adapter update and map embedding are initially zero, so its initial output matches that of the pretrained generator.

\subsection{Physicist: object-level planning supervised by simulation}
\label{sec:physicist}

The physicist builds an object-level motion plan by predicting a trajectory for each $4\times4$-pixel \textbf{cell} in the first frame (\cref{fig:method}(c)).
When a block tips after a collision, its top and base rotate together but can travel very different distances.
An affine model lets each cell propose trajectories for other cells by adjusting its own motion prediction for their relative positions.
To favor proposals from the same object, the physicist weights each proposal by the similarity between the two cells' identity codes.
For each cell, the weighted geometric median of the proposed trajectories gives a single trajectory over the full video.

\paragraph{Cell predictions.}
A $32\times32$-pixel first-frame token contains $8\times8$ cells.
Two small heads read the final-layer feature of the token containing cell $c$, together with the pixels of that cell.
Let $\mathbf{p}_c$ denote its center in the first frame.
The heads predict a 16-dimensional identity code $\mathbf{e}_c$, used to associate cells belonging to the same object, and an initial depth $z_c$, used later to resolve visibility.
At video-frame index $\tau$ (zero at the first frame), they also predict a displacement $\boldsymbol{\Delta}_c(\tau)\in\mathbb{R}^3$ and affine coefficients $J_c(\tau)\in\mathbb{R}^{3\times2}$.
The three displacement components give horizontal motion, vertical motion and change in depth relative to the first frame.
We subtract the values of both $\boldsymbol{\Delta}_c$ and $J_c$ at $\tau=0$, anchoring all motion proposals to zero in the first frame.

\paragraph{Affine proposals.}
Each cell $j$ can propose how another cell $c$ will move.
It starts with its own predicted displacement and adjusts it according to the initial offset from $j$ to $c$:
\begin{equation}
  \mathbf{v}_{j\to c}(\tau) = \boldsymbol{\Delta}_j(\tau) + J_j(\tau)\,(\mathbf{p}_c - \mathbf{p}_j).
  \label{eq:proposal}
\end{equation}
Here $j$ supplies the proposal and $c$ is the cell whose motion is being estimated.
The matrix $J_j(\tau)$ maps their two-dimensional position offset to a correction in the three displacement components.
A cell near the base of the tipping block can thus propose a larger displacement for the top of the block than for itself.

\paragraph{Grouping by identity.}
To determine how much each proposal should contribute to cell $c$, we compare the cells' identity codes.
Its weight for the proposal from $j$ is
\begin{equation}
  w_{cj} = \frac{\exp\!\big(-\|\mathbf{e}_c - \mathbf{e}_j\|_2^2\big)}{\sum_k \exp\!\big(-\|\mathbf{e}_c - \mathbf{e}_k\|_2^2\big)},
  \label{eq:group}
\end{equation}
where $k$ ranges over all first-frame cells.
Similar codes receive larger weights, and the weights for each receiving cell $c$ sum to one.
This gives a soft grouping: a cell on the block can draw on other parts of that block, including distant ones, while giving little weight to a nearby cell on the ball.
The codes are learned with simulated object identities.
The weighting rule itself has no trainable parameters and requires neither category labels nor a predefined object count.

\paragraph{Trajectory consensus.}
We combine the proposals for $c$ over the \textbf{whole trajectory}.
Let $\mathbf{v}_{j\to c}$ denote the displacements proposed by $j$ for $c$, concatenated over all future frames, and let $\boldsymbol{\mu}$ denote a candidate trajectory of the same length.
The final trajectory of $c$ is their weighted geometric median:
\begin{equation}
  \bar{\boldsymbol{\Delta}}_c = \operatorname*{arg\,min}_{\boldsymbol{\mu}} \; \sum_j w_{cj}\, \big\|\mathbf{v}_{j\to c} - \boldsymbol{\mu}\big\|_2 .
  \label{eq:plan}
\end{equation}
We approximate this minimum with five Weiszfeld iterations~\cite{weiszfeld1937point}.
An outlying proposal has limited influence when its total weight is small.
Because the distance in \cref{eq:plan} is measured over the entire trajectory, disagreement at one frame can affect the consensus at another.
We therefore use the same full grid of future frames during training and inference.
The result is a trajectory for every first-frame cell, informed by other cells of its object.
This pooling encourages coherent motion while leaving exact rigidity unconstrained.
\Cref{sec:painter} uses these trajectories and initial depths to determine which first-frame content is visible at each future location.

\subsection{Painter: from plan to pixels}
\label{sec:painter}

A fixed renderer turns the motion plan into a transport map, which guides the painter at every denoising step.
The plan states where the content of each cell goes, whereas the painter needs to know which content belongs at each location.
The renderer $\mathcal{R}$ converts this Lagrangian description into an Eulerian one (\cref{fig:method}(c)).
At each frame $\tau$, every cell is moved from its center by its planned image displacement $\bar{\boldsymbol{\Delta}}^{uv}_c(\tau)$, and target cell $q$ keeps the nearest projected source cell $c^\star_\tau(q)$,
\begin{equation}
  c^{\star}_{\tau}(q) = \operatorname*{arg\,min}_{c \,:\, \pi(\mathbf{p}_c + \bar{\boldsymbol{\Delta}}^{uv}_c(\tau)) = q} \; z_c + \bar{\Delta}^{z}_c(\tau),
  \label{eq:render}
\end{equation}
where $\pi$ maps a position to its grid cell. Superscripts $uv$ and $z$ select the image-plane and depth components of the consensus displacement.
From target center $\mathbf{p}_q$ we sample the source color at $\mathbf{p}_q-\bar{\boldsymbol{\Delta}}^{uv}_{c^\star}(\tau)$, with $c^\star=c^\star_\tau(q)$. Colors are averaged per cell and standardized per image. An empty target has zero color and a revealed-region flag (\cref{fig:method}(c), hatched).
The map, a coarse appearance draft along the plan, conditions the generated motion but does not guarantee exact execution; the painter synthesizes detail and newly revealed regions.
Every four consecutive frames are stacked along the channels, matching the temporal compression of the latents, which gives a map $\mathbf{m}$ aligned with $\mathbf{x}^{1:F}$.

We add this map to the video tokens through a zero-initialized patch embedding $E_{\mathbf{m}}$ that maps the $8\times8$ cells of a token to one vector:
\begin{equation}
  \mathcal{T}_v \leftarrow \mathcal{T}_v + E_{\mathbf{m}}(\mathbf{m}) .
  \label{eq:inject}
\end{equation}
The map is the same at every denoising step and is not noised, so the plan acts as a fixed instruction throughout sampling.

\subsection{Training and inference}
\label{sec:training}

Both passes are trained in one run on \dataset (\cref{fig:method}(a)); every iteration updates the physicist and then the painter.

\paragraph{Physicist.}
The physicist forms the plan of every first frame in the batch exactly as at inference, with the identity codes it predicts, the geometric median and the full grid of future frames, and is supervised with first-frame depth targets $z^{*}_c$ and the simulated motion $\boldsymbol{\Delta}^{*}_c(\tau)$ of every cell, which is zero for the background.
Let $\mathcal{S}$ contain all first-frame cells and $\mathcal{O}_c$ those in $c$'s true group, with one group for background. The target $\mathbf{u}_c$ is uniform on $\mathcal{O}_c$ and zero elsewhere. The predicted distribution is $\mathbf{w}_c=(w_{cj})_{j\in\mathcal{S}}$. We use three losses,
\begin{align}
  \mathcal{L}_{\text{plan}} &= \big\| \bar{\boldsymbol{\Delta}}_c(\tau) - \boldsymbol{\Delta}^{*}_c(\tau) \big\|_1,
  \qquad \mathcal{L}_{z} = \big| z_c - z^{*}_c \big|, \nonumber \\
  \mathcal{L}_{\text{grp}} &= \mathrm{KL}\big(\mathbf{u}_c \,\|\, \mathbf{w}_c\big) \,/\, \log\!\big(|\mathcal{S}| / |\mathcal{O}_c|\big),
  \label{eq:phys}
\end{align}
where $\mathrm{KL}$ is Kullback--Leibler divergence and set cardinalities count cells.
Because $\mathcal{L}_{\text{plan}}$ is applied to the consensus itself, an error in the grouping that changes the plan is penalized directly, and $\mathcal{L}_{\text{grp}}$, which vanishes exactly when $\mathbf{w}_c = \mathbf{u}_c$, encourages the codes to distinguish objects.
$\mathcal{L}_{\text{grp}}$ is divided by its value when all identity codes coincide, so that this uninformative grouping costs 1 for every group size; $\mathcal{L}_{z}$ is applied only where a reliable depth target is available.
Image displacements are measured in units of the image width and height, and depths in units of a reference depth per scene.
Each loss is averaged with balanced weights, half on the background and half on the objects, every object counting equally; $\mathcal{L}_{\text{plan}}$ is evaluated on sampled cells and frames, but the consensus of each sampled cell still pools all cells and all frames.
The physicist minimizes
\begin{equation}
  \mathcal{L}_{\Phi} = \lambda_{\text{plan}} \mathcal{L}_{\text{plan}} + \lambda_{\text{grp}} \mathcal{L}_{\text{grp}} + \lambda_{z} \mathcal{L}_{z} ,
  \label{eq:total}
\end{equation}
with fixed weights given in \cref{sec:supp_setup}.
Since the physicist needs only first frames, each iteration also passes extra first frames through it with $\mathcal{L}_{\Phi}$ alone.

\paragraph{Painter.}
The painter is trained with $\mathcal{L}_{\text{FM}}$ on maps rendered from the simulated motion, with $t$ drawn from $\mathcal{U}(0.02, 1)$, and the overall objective is
{\setlength{\abovedisplayskip}{3pt}\setlength{\belowdisplayskip}{3pt}%
\begin{equation}
  \mathcal{L} = \mathcal{L}_{\Phi} + \mathcal{L}_{\text{FM}} .
  \label{eq:overall}
\end{equation}
}%
The two terms act on disjoint parameters and are minimized with separate optimizers: $\mathcal{L}_{\Phi}$ reaches only the physicist update and the heads, and $\mathcal{L}_{\text{FM}}$ only the painter update and $E_{\mathbf{m}}$.

\paragraph{Inference.}
The plan is computed once from the first frame and the prompt and rendered into a map, which replaces the map of the simulated motion used in training, and the painter generates the video with the standard sampler of the base model.

\section{Experiments}
\label{sec:exp}

\subsection{Setup}
\label{sec:setup}

We build \method on Cosmos3-Edge~\cite{nvidia2026cosmos3} and Wan2.2-TI2V-5B~\cite{wan2025wan} and train it for 7,500 iterations at a resolution of $640\times352$.

\begin{table*}[tbp]
  \centering
  \footnotesize
  \setlength{\tabcolsep}{5.2pt}
  \begin{adjustbox}{max width=\linewidth}
  \begin{tabular}{l cc c cccccc}
    \toprule
    & \multicolumn{2}{c}{Collision outcome} & \multicolumn{7}{c}{Visual quality} \\
    \cmidrule(lr){2-3} \cmidrule(lr){4-10}
    Method & Move$_\text{dir}$ $\uparrow$ & BAcc$_\text{dir}$ $\uparrow$ & FVD $\downarrow$ & Aesth. $\uparrow$ & Imag. $\uparrow$ & Subj. $\uparrow$ & Back. $\uparrow$ & I2V-S $\uparrow$ & I2V-B $\uparrow$ \\
    \midrule
    \rowcolor{TableSectionBg}
    \multicolumn{10}{l}{\emph{Zero-shot}} \\
    Cosmos3-Edge~\cite{nvidia2026cosmos3} & 0.051 & \textbf{0.480} & 452.9 & 40.7 & 58.5 & 97.5 & 96.5 & 95.5 & 98.0 \\
    Wan2.2-TI2V-5B~\cite{wan2025wan} & 0.361 & 0.204 & 802.1 & 38.6 & 54.2 & 86.2 & 91.9 & 82.5 & 86.6 \\
    HunyuanVideo-1.5~\cite{wu2025hunyuanvideo15} & \textbf{0.515} & 0.411 & \textbf{154.9} & \textbf{42.3} & \textbf{63.7} & \textbf{97.9} & \textbf{97.4} & \textbf{96.5} & \textbf{98.3} \\
    LTX-2.5~\cite{hacohen2026ltx2} & 0.375 & 0.218 & 519.2 & 41.9 & 59.9 & 91.7 & 94.9 & 95.5 & 97.9 \\
    Kandinsky 6.0 Lite~\cite{kandinsky2026video} & 0.240 & 0.241 & 556.5 & 41.3 & 60.6 & 90.3 & 94.3 & 92.9 & 96.2 \\
    \midrule
    \rowcolor{TableSectionBg}
    \multicolumn{10}{l}{\emph{Trained on \dataset from Cosmos3-Edge}} \\
    Standard fine-tuning & 0.692 & 0.708 & 36.0 & 41.7 & 60.0 & \textbf{98.4} & \textbf{97.2} & 95.3 & \textbf{97.8} \\
    VideoREPA~\cite{zhang2025videorepa} & 0.662 & 0.676 & 35.5 & 41.5 & 59.7 & 98.3 & \textbf{97.2} & 95.3 & \textbf{97.8} \\
    PhysisForcing~\cite{zhang2026physisforcing} & 0.657 & 0.684 & 35.2 & 41.5 & 59.8 & 98.3 & \textbf{97.2} & 95.3 & \textbf{97.8} \\
    Force Prompting$^\dagger$~\cite{gillman2025force} & 0.490 & 0.548 & 65.7 & 40.6 & 59.1 & 98.2 & 97.0 & 95.2 & 97.7 \\
    Goal Force$^\dagger$~\cite{gillman2026goal}, direct & 0.494 & 0.570 & 53.2 & 40.8 & 59.3 & 98.2 & 97.0 & 95.3 & \textbf{97.8} \\
    Goal Force$^\ddagger$~\cite{gillman2026goal}, goal & 0.669 & 0.648 & 51.2 & 40.6 & 59.1 & 98.1 & 96.9 & 95.2 & 97.7 \\
    \method (ours) & \textbf{0.802} & \textbf{0.832} & \textbf{26.9} & \textbf{41.9} & \textbf{60.1} & \textbf{98.4} & \textbf{97.2} & \textbf{95.4} & \textbf{97.8} \\
    \midrule
    \rowcolor{TableSectionBg}
    \multicolumn{10}{l}{\emph{Trained on \dataset from Wan2.2-TI2V-5B}} \\
    Standard fine-tuning & 0.263 & 0.596 & 73.8 & 41.8 & 59.2 & \textbf{98.5} & \textbf{97.4} & 95.4 & 97.9 \\
    VideoREPA~\cite{zhang2025videorepa} & 0.711 & 0.583 & 37.0 & 41.3 & 59.3 & 98.2 & 97.0 & 95.2 & 97.8 \\
    PhysisForcing~\cite{zhang2026physisforcing} & 0.655 & 0.673 & 31.7 & 41.6 & 59.7 & 98.4 & 97.3 & 95.4 & 97.9 \\
    Force Prompting$^\dagger$~\cite{gillman2025force} & 0.580 & 0.551 & 67.6 & 41.0 & 58.3 & 98.1 & 97.0 & 95.1 & 97.8 \\
    Goal Force$^\dagger$~\cite{gillman2026goal}, direct & 0.443 & 0.567 & 69.8 & 40.8 & 58.4 & 98.2 & 97.1 & 95.2 & 97.8 \\
    Goal Force$^\ddagger$~\cite{gillman2026goal}, goal & 0.662 & 0.674 & 64.7 & 40.8 & 58.3 & 98.2 & 97.0 & 95.1 & 97.8 \\
    \method (ours) & \textbf{0.823} & \textbf{0.847} & \textbf{21.4} & \textbf{42.4} & \textbf{60.0} & 98.4 & \textbf{97.4} & \textbf{95.5} & \textbf{98.0} \\
    \bottomrule
  \end{tabular}
  \end{adjustbox}
  \caption{\textbf{Results on the \dataset benchmark} (514 videos, 726 scored objects, 429 of which should move).
  $^\dagger$Receives a force from the initial motion of the released object and $^\ddagger$the motion of the first object it hits, both computed from the simulation.
  VBench and I2V scores are percentages. I2V-S and I2V-B measure subject and background consistency with the input image. Motion smoothness and dynamic degree are omitted because they are nearly identical across models.
  Bold marks the best value per block, including ties.
  }
  \label{tab:main}
\end{table*}

\paragraph{Training and sampling.}
Training uses 165-frame clips, repeating the last frame of shorter videos. Each iteration uses eight video clips and 64 additional first frames for the physicist.
Each role has its own AdamW optimizer~\cite{loshchilov2019decoupled}, with a learning rate of $10^{-4}$, 300 warm-up iterations and a linear decay over the last 2,000 iterations.
\method generates 165 frames. The main \dataset benchmark uses the first 121 frames, and RigidBench uses the first 49.
We use the official Cosmos3-Edge pipeline with 35 sampling steps and Wan2.2-TI2V-5B with 40 UniPC steps~\cite{zhao2023unipc}, both without classifier-free guidance.

\paragraph{Baselines.}
We compare with two groups of models.
The first group is trained on \dataset from the same base models with the same videos, prompts and resolution: standard fine-tuning trains a LoRA of the same rank with $\mathcal{L}_{\text{FM}}$ alone, and we reimplement four physics-aware methods.
VideoREPA~\cite{zhang2025videorepa} and PhysisForcing~\cite{zhang2026physisforcing} add feature alignment losses, and Force Prompting~\cite{gillman2025force} and Goal Force~\cite{gillman2026goal} add a control branch conditioned on forces computed from the simulation, which reveal part of the outcome.
Fine-tuned baselines train on 121-frame clips for up to 7,500 iterations and generate 121 frames without classifier-free guidance.
The second group is used zero-shot: the two base models and three recent open video models, HunyuanVideo-1.5~\cite{wu2025hunyuanvideo15}, LTX-2.5~\cite{hacohen2026ltx2} and Kandinsky 6.0 Lite~\cite{kandinsky2026video}.
For each zero-shot model, we use its official sampler and guidance settings at the lowest supported resolution of at least $640\times352$, then resize its outputs to $640\times352$ for evaluation.
On \dataset, all models receive the benchmark first frames and prompts (\cref{sec:dataset}) and are evaluated on 121 frames.

\paragraph{Metrics.}
For each scored object of the benchmark, we decide whether the generated video sets it in motion: we track it with SAM~2~\cite{ravi2024sam2} from its box in the first frame, compensate for camera motion and count it as moved when its displacement exceeds 5 pixels (at a width of 1280 pixels) for three consecutive frames.
An object that should move counts as correct only if it moves and its largest displacement points within $60^\circ$ of the simulated one; Move$_\text{dir}$ is the fraction of these objects that are correct.
Since Move$_\text{dir}$ does not penalize motion of objects that should stay, we also report the balanced accuracy BAcc$_\text{dir}$, the mean of Move$_\text{dir}$ and the fraction of resting objects that stay at rest, so that moving everything or nothing scores at most 0.5.
Visual quality is measured by the Fr\'echet video distance (FVD)~\cite{unterthiner2018accurate} against the ground-truth videos, by aesthetic and imaging quality and subject and background consistency from VBench~\cite{huang2023vbench}, and by the image-to-video (I2V) consistencies of VBench++~\cite{huang2024vbenchpp}.

\subsection{Results on \dataset}
\label{sec:main}

\begin{figure*}[t]
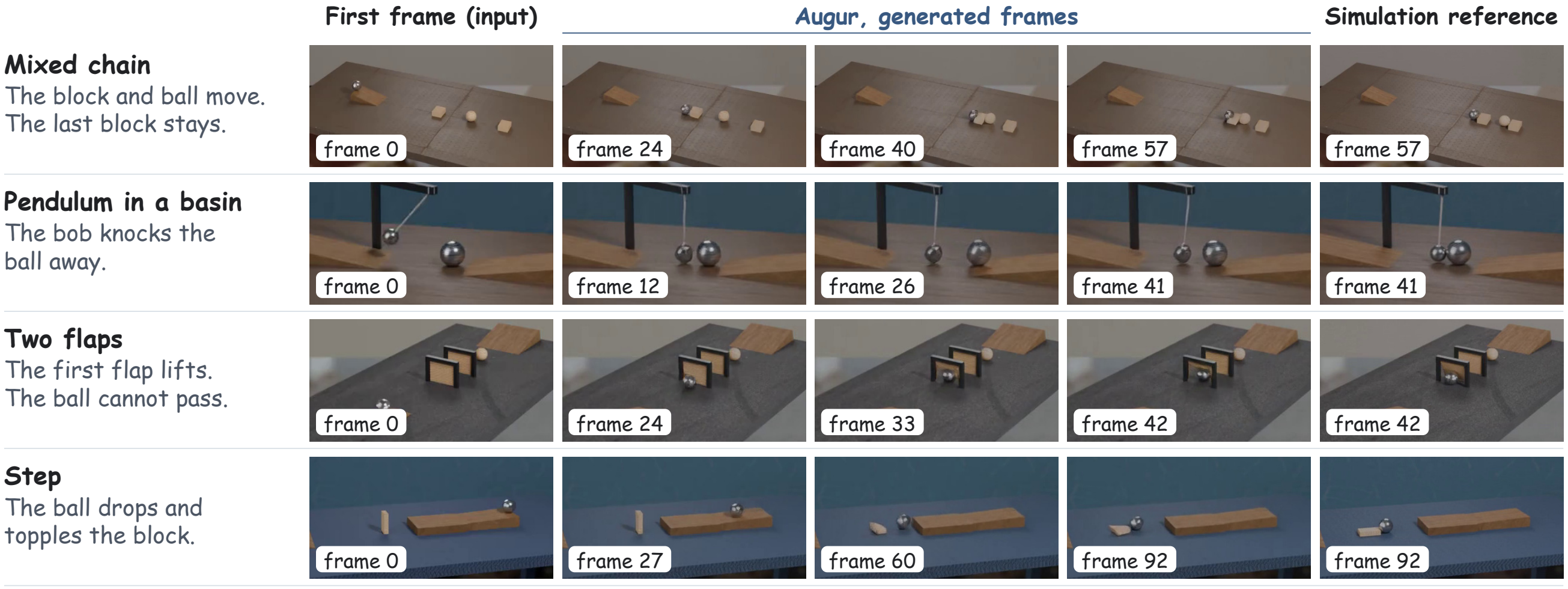

  \centering
  \qualipanel{1}
  \caption{\textbf{Generated collisions on the \dataset benchmark.}
  The four examples use \method on Cosmos3-Edge and span a mixed chain, a pendulum, a pair of flaps and a step.
  Each row shows the conditioning frame, three generated frames, and the final reference frame.
  All scored objects match the reference motion state and satisfy the direction criterion for movers.
  Travel distances and final positions can differ.}
  \label{fig:quali_main}
\end{figure*}

\Cref{tab:main} compares all models on the 514 benchmark videos. We first evaluate the motion state and direction of individual objects, then examine how those scores relate to the rendered trajectories.
Without training on \dataset, all five models reach a BAcc$_\text{dir}$ of only 0.204 to 0.480, below the 0.5 of leaving every object at rest, and at most about half of the objects that should move do so in the right direction (Move$_\text{dir}$ of at most 0.515); their FVD is also at least twice that of any model trained on \dataset.
Training on \dataset improves BAcc$_\text{dir}$ and FVD for both base models, but the physics-aware methods do not consistently exceed standard fine-tuning.
On Cosmos3-Edge, all of them score below standard fine-tuning on both outcome measures, even though Force Prompting and Goal Force receive forces computed from the simulation; these force-conditioned models also raise FVD from 36.0 to 51.2 or more.
On Wan2.2-TI2V-5B, all of them reach a higher Move$_\text{dir}$ than standard fine-tuning, but only two of them a higher BAcc$_\text{dir}$.
\method achieves the best collision outcomes on both base models.
On Cosmos3-Edge, it reaches a Move$_\text{dir}$ of 0.802 and a BAcc$_\text{dir}$ of 0.832, 0.11 and 0.12 above standard fine-tuning and at least 0.13 and 0.14 above every physics-aware baseline.
On Wan2.2-TI2V-5B, it reaches 0.823 and 0.847, 0.56 and 0.25 above standard fine-tuning and at least 0.11 and 0.17 above every physics-aware baseline.
Keeping the painter fixed and replacing the predicted transport map with one derived from simulated motion raises BAcc$_\text{dir}$ to 0.967 on Cosmos3-Edge and 0.963 on Wan2.2-TI2V-5B. This comparison captures the combined effect of correcting trajectories, object grouping and depth.
With its own predicted plans, \method also produces videos closer to the ground truth, with an FVD of 26.9 on Cosmos3-Edge and 21.4 on Wan2.2-TI2V-5B against at least 35.2 and 31.7 for the other models trained from the same base model, while its VBench and I2V scores remain on par with those of standard fine-tuning.

\paragraph{Motion and appearance.}
We use object masks and trajectories to check whether gains in collision outcomes translate to more accurate object paths (\cref{tab:own_geometry,tab:own_appearance}).
Compared with standard fine-tuning, object-mask intersection over union (IoU) rises from 0.506 to 0.631 on Cosmos3-Edge and from 0.481 to 0.650 on Wan2.2-TI2V-5B. Chamfer distance falls from 0.053 to 0.013 and from 0.074 to 0.012, respectively.
On Cosmos3-Edge, whole-frame structural similarity (SSIM) changes only from 0.934 to 0.935. The geometry metrics reveal differences in object motion that can have little effect on a whole-frame score.

\paragraph{Qualitative results.}
\Cref{fig:quali_main} shows what the object-level scores capture. In the mixed chain, the impact propagates through multiple objects and leaves the last block at rest. With two flaps, the ball lifts the first flap and stays on the near side of the gate. The pendulum and step illustrate a swinging collider and a ball that changes height before impact. Comparing the last generated and reference frames also shows differences in travel distance despite agreement in motion state and direction. \Cref{sec:supp_quali} shows eight more examples.

\subsection{Ablation study}
\label{sec:ablation}

\begin{table}[htbp]
  \centering
  \footnotesize
  \setlength{\tabcolsep}{2.0pt}
  \begin{adjustbox}{max width=\linewidth}
  \begin{tabular}{l cc cc}
    \toprule
    & \multicolumn{2}{c}{\dataset} & \multicolumn{2}{c}{RigidBench} \\
    \cmidrule(lr){2-3} \cmidrule(lr){4-5}
    Variant (Cosmos3-Edge) & \shortstack{Move$_\text{dir}$\\$\uparrow$} & \shortstack{BAcc$_\text{dir}$\\$\uparrow$} & \shortstack{Move$_\text{dir}$\\$\uparrow$} & \shortstack{BAcc$_\text{dir}$\\$\uparrow$} \\
    \midrule
    Standard fine-tuning & 0.692 & 0.708 & 0.097 & 0.497 \\
    \enspace + high-noise training & 0.790 & 0.771 & 0.213 & 0.551 \\
    \enspace + moving-region loss weight & \textbf{0.811} & 0.616 & 0.213 & 0.509 \\
    \enspace + physics losses, no plan & 0.487 & 0.476 & 0.144 & 0.478 \\
    \method & 0.802 & \textbf{0.832} & \textbf{0.224} & \textbf{0.567} \\
    \bottomrule
  \end{tabular}
  \end{adjustbox}
  \caption{\textbf{What the plan contributes.}
  High-noise training samples $t$ with a timestep shift of 5, the moving-region loss weight gives moving tokens half of $\mathcal{L}_{\text{FM}}$ and the third variant trains the painter LoRA with the physics losses of \method through the same heads but never shows it a plan.
  Evaluation uses 121 frames on \dataset and 49 on RigidBench.
  Bold marks the best value in each column.}
  \label{tab:ablation}
\end{table}

We test whether changes to denoiser training can recover the gains of explicit motion planning when the denoiser receives no plan during generation (\cref{tab:ablation}).
All three variants start from Cosmos3-Edge and match \method's training data, clip length, number of updates and learning-rate schedule.
The high-noise variant samples $t$ uniformly and maps it to $5t/(1+4t)$ to weaken motion cues in the target.
A second gives moving regions greater weight in the flow-matching loss.
A third attaches \method's heads to the painter LoRA, computes $\mathcal{L}_{\Phi}$ in a first-frame pass and adds it to $\mathcal{L}_{\text{FM}}$. At inference, the painter uses its standard image-to-video inputs.
On \dataset, high-noise training raises Move$_\text{dir}$ from 0.692 to 0.790 and BAcc$_\text{dir}$ from 0.708 to 0.771, about half of the gain of \method in BAcc$_\text{dir}$.
The moving-region loss weight reaches the highest Move$_\text{dir}$ (0.811) but also sets most resting objects in motion, so its BAcc$_\text{dir}$ falls to 0.616, below standard fine-tuning.
Adding the physics losses of \method to the painter without giving it a plan lowers BAcc$_\text{dir}$ to 0.476, so this supervision alone does not help the painter.
All three variants have a lower BAcc$_\text{dir}$ than \method. The geometry measurements follow the same pattern. High-noise training raises object-mask IoU from 0.506 to 0.545, and explicit planning reaches 0.631. The variant with physics losses without plan conditioning scores below standard fine-tuning on motion overlap and mask geometry (\cref{tab:own_geometry}). On RigidBench, the three variants reach a Move$_\text{dir}$ of at most 0.213 and a BAcc$_\text{dir}$ of at most 0.551, below the corresponding scores of \method.

\subsection{Generalization to an external benchmark}
\label{sec:external}

\begin{figure*}[t]
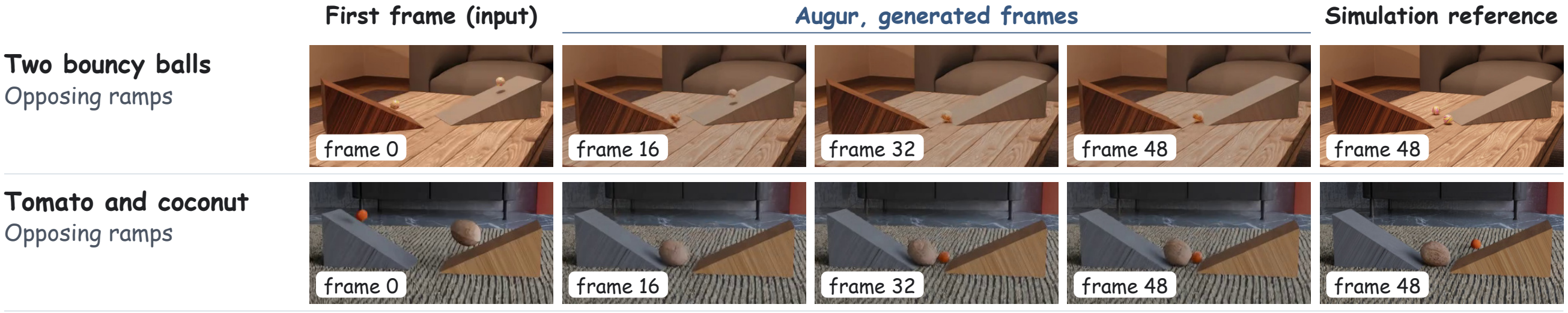

  \centering
  \qualipanel{3}
  \caption{\textbf{Generated collisions on RigidBench.}
  Two opposing-ramp examples generated by \method on Wan2.2-TI2V-5B.
  Both objects roll toward the gap in each example. The reference frames show differences in travel distance and final position.}
  \label{fig:rigid_main}
\end{figure*}

We next examine how the learned plans transfer to RigidBench~\cite{jain2026rigidbench}. We evaluate \method on all 100 simulated scenes, including three tasks in which objects start in mid-air.
The layouts, objects and rendering differ from ours: the rolling objects are everyday items such as fruits, bottles and cans, and the benchmark provides its own outcome-free prompts.
We label each scored object by applying the scorer of \cref{sec:setup} to the benchmark's reference videos; these labels agree with the simulation at a balanced accuracy of 0.958.

\begin{table}[htbp]
  \centering
  \footnotesize
  \setlength{\tabcolsep}{4.0pt}
  \begin{adjustbox}{max width=\linewidth}
  \begin{tabular}{l cc cc}
    \toprule
    & \multicolumn{2}{c}{Cosmos3-Edge} & \multicolumn{2}{c}{Wan2.2-TI2V-5B} \\
    \cmidrule(lr){2-3} \cmidrule(lr){4-5}
    Method & Move$_\text{dir}$ $\uparrow$ & BAcc$_\text{dir}$ $\uparrow$ & Move$_\text{dir}$ $\uparrow$ & BAcc$_\text{dir}$ $\uparrow$ \\
    \midrule
    Zero-shot & \textbf{0.287} & 0.152 & \textbf{0.301} & 0.175 \\
    Standard fine-tuning & 0.097 & 0.497 & 0.120 & 0.525 \\
    VideoREPA & 0.130 & 0.492 & \underline{0.181} & 0.528 \\
    PhysisForcing & 0.106 & 0.508 & \underline{0.181} & 0.531 \\
    Force Prompting & 0.097 & 0.497 & 0.144 & 0.551 \\
    Goal Force, direct & 0.185 & 0.506 & 0.171 & 0.534 \\
    \method (ours) & \underline{0.224} & \textbf{0.567} & 0.175 & \textbf{0.560} \\
    \bottomrule
  \end{tabular}
  \end{adjustbox}
  \caption{\textbf{Generalization to RigidBench.}
  Bold marks the best value in each column, and underlining marks the best trained model where it differs, including ties.
  Force-conditioned baselines receive the median training force, as RigidBench has none.
  }
  \label{tab:external}
\end{table}

\Cref{tab:external} reports the results on RigidBench.
Despite these differences, \method achieves the highest BAcc$_\text{dir}$ on both base models, 0.567 and 0.560, while the trained baselines reach at most 0.508 and 0.551, close to the 0.5 obtained by leaving every object at rest.
Its advantage comes from balancing the two kinds of objects: it keeps more than 0.9 of the resting objects at rest, like the most conservative baselines, and reaches a higher Move$_\text{dir}$ than all trained baselines on Cosmos3-Edge and all but two on Wan2.2-TI2V-5B.
The zero-shot base models reach the highest Move$_\text{dir}$.
Nearly~every~object moves in their videos, often away from its reference collision. Their BAcc$_\text{dir}$ is 0.152 and 0.175, respectively.
In \cref{fig:rigid_main}, two bouncy balls and a tomato--coconut pair roll down opposing ramps. Both generated clips reproduce motion toward the gap. Their contact timing and travel distances can differ from the references. In the supplementary geometry comparison, both backbones have whole-frame SSIM above 0.84 and spatial motion IoU below 0.15 (\cref{tab:rigid_geometry,tab:rigid_appearance}). Motion state, direction and trajectory overlap describe complementary aspects of transfer. \Cref{sec:supp_quali} provides six more examples.

\section{Motion-State Leakage and Collision Outcomes}
\label{sec:motion_analysis}

\begin{figure}[tbp]
  \centering
  \includegraphics[width=\linewidth]{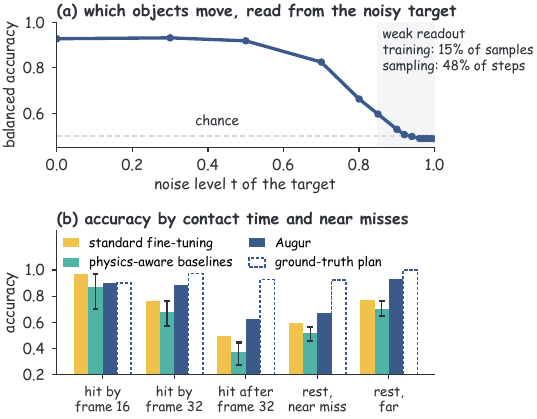}
  \caption{\textbf{Motion information and outcome timing.}
  (a)~Balanced accuracy of distinguishing moving and resting objects from noisy target latents.
  The high-noise region receives 48\% of the Wan2.2-TI2V-5B sampling steps and 15\% of uniformly drawn noise levels.
  (b)~Collision-outcome accuracy for Cosmos3-Edge models by contact timing and near misses.
  For the physics-aware baselines, bars and whiskers show the mean and range across five configurations. Dashed bars use ground-truth plans.}
  \label{fig:analysis}
\end{figure}

\paragraph{Motion-state leakage.}
Predicting which objects will move from the initial scene is central to collision reasoning.
During diffusion training, however, the denoiser also sees noisy future frames that may already reveal part of the outcome.
We encode the canonical side-view reference videos with the Wan2.2-TI2V-5B autoencoder and add noise to the future latents as in \cref{eq:fm}.
To measure how much motion information survives at each noise level, we compare the noisy future latents with the clean first-frame latent within each object's initial bounding box on \dataset.
We choose a threshold on half of the mechanisms and measure its balanced accuracy on the other half.
Accuracy exceeds 0.9 for $t \le 0.5$ and 0.8 for $t \le 0.7$, and approaches chance above $t \approx 0.85$ (\cref{fig:analysis}(a)).
The readout quantifies cue availability. Uniformly sampling $t$ allocates 15\% of training examples to this high-noise region, whereas the Wan2.2-TI2V-5B sampler spends 48\% of its steps there. Early denoising steps are also where coarse motion forms~\cite{li2026video,han2026physics}.
The scored moving objects occupy a median of 0.5\% of the video tokens, so their motion has little weight in the token-averaged flow-matching loss.

\paragraph{Accuracy by contact timing.}
We next examine two cases in which the predicted outcome depends on how far motion propagates: an object may be struck late in a collision sequence, or a moving object may pass close by and leave it at rest.
We score each object as in \cref{sec:setup}, grouping movers by their frame of first contact and resting objects by whether a moving body passes within 1.5 body lengths (\cref{fig:analysis}(b)).
On Cosmos3-Edge, standard fine-tuning and the physics-aware baselines score 0.70 to 0.97 on objects hit within the first 16 frames. Their accuracy falls to 0.27 to 0.50 on later hits after frame 32 and to 0.46 to 0.59 on near misses.
\method reaches 0.63 and 0.67 on these two groups, and the painter conditioned on ground-truth plans reaches 0.93 and 0.92.
Contact timing and near misses expose different errors. A generated collision can stop too early and miss a later contact, or it can move an object that should have stayed at rest. The improvement with ground-truth plans is especially large for these groups.

\section{Limitations}
\label{sec:limitations}

Trained on simulated rigid-body collisions, \method is less reliable on unfamiliar objects and layouts.
A single plan cannot express uncertainty when several outcomes fit the first frame and prompt.
The planner does not explicitly enforce rigid-body constraints or conservation laws, and its errors can propagate to the video.

\section{Conclusion}
\label{sec:conclusion}

We identified motion-state leakage in diffusion training and introduced \method to plan object motion explicitly from the first frame and prompt before rendering.
To supply a benchmark with per-object 3D ground truth and a large training set with the same supervision, we built \dataset.
On this benchmark, \method achieves 83.2\% direction-aware balanced accuracy on Cosmos3-Edge and 84.7\% on Wan2.2-TI2V-5B.
These scores exceed the strongest baseline on each backbone by 18\% and 26\%, respectively, while visual quality remains comparable.
Beyond rigid-body collisions, we aim to learn explicit motion plans from real videos and extend them to interactions involving deformation and flow.

\clearpage
\endgroup
{\small
  \bibliographystyle{ieeenat_fullname}
  \bibliography{main}

@misc{brooks2024video,
  title        = {Video generation models as world simulators},
  author       = {Brooks, Tim and Peebles, Bill and Holmes, Connor and others},
  howpublished = {OpenAI technical report},
  url          = {https://openai.com/research/video-generation-models-as-world-simulators},
  year         = {2024}
}

@article{tragoudaras2025newtonian,
  title   = {Evaluating {Newtonian} Mechanics in Video Generative Models with Real Physical Systems},
  author  = {Antonios Tragoudaras and Chenyu Zhang and Daniil Cherniavskii and Antonios Vozikis and Thijmen Nijdam and Derck W. E. Prinzhorn and others},
  journal = {arXiv preprint arXiv:2504.02918},
  year    = {2025}
}

@inproceedings{bansal2025videophy,
  title   = {{VideoPhy-2}: A Challenging Action-Centric Physical Commonsense Evaluation in Video Generation},
  author  = {Hritik Bansal and Clark Peng and Yonatan Bitton and Roman Goldenberg and Aditya Grover and Kai-Wei Chang},
  booktitle= {International Conference on Learning Representations},
  year    = {2026}
}

@inproceedings{meng2024world,
  title   = {Towards World Simulator: Crafting Physical Commonsense-Based Benchmark for Video Generation},
  author  = {Fanqing Meng and Jiaqi Liao and Xinyu Tan and Wenqi Shao and Quanfeng Lu and Kaipeng Zhang and others},
  booktitle= {International Conference on Machine Learning},
  year    = {2025}
}

@inproceedings{li2025worldmodelbench,
  title   = {{WorldModelBench}: Judging Video Generation Models As World Models},
  author  = {Dacheng Li and Yunhao Fang and Yukang Chen and Shuo Yang and Shiyi Cao and Justin Wong and others},
  booktitle= {Advances in Neural Information Processing Systems, Datasets and Benchmarks Track},
  year    = {2025}
}

@inproceedings{motamed2025generative,
  title   = {Do generative video models understand physical principles?},
  author  = {Saman Motamed and Laura Culp and Kevin Swersky and Priyank Jaini and Robert Geirhos},
  booktitle= {Proceedings of the IEEE/CVF Winter Conference on Applications of Computer Vision},
  year    = {2026}
}

@inproceedings{kang2024far,
  title   = {How Far is Video Generation from World Model: A Physical Law Perspective},
  author  = {Bingyi Kang and Yang Yue and Rui Lu and Zhijie Lin and Yang Zhao and Kaixin Wang and Gao Huang and Jiashi Feng},
  booktitle= {International Conference on Machine Learning},
  year    = {2025}
}

@inproceedings{huang2023vbench,
  title   = {{VBench}: Comprehensive Benchmark Suite for Video Generative Models},
  author  = {Ziqi Huang and Yinan He and Jiashuo Yu and Fan Zhang and Chenyang Si and Yuming Jiang and others},
  booktitle= {Proceedings of the IEEE/CVF Conference on Computer Vision and Pattern Recognition},
  year    = {2024}
}

@article{unterthiner2018accurate,
  title   = {Towards Accurate Generative Models of Video: A New Metric \& Challenges},
  author  = {Thomas Unterthiner and Sjoerd van Steenkiste and Karol Kurach and Raphael Marinier and Marcin Michalski and Sylvain Gelly},
  journal = {arXiv preprint arXiv:1812.01717},
  year    = {2018}
}

@article{nvidia2025cosmos,
  title   = {Cosmos World Foundation Model Platform for Physical {AI}},
  author  = {{NVIDIA} and Niket Agarwal and Arslan Ali and Maciej Bala and Yogesh Balaji and others},
  journal = {arXiv preprint arXiv:2501.03575},
  year    = {2025}
}

@article{kong2024hunyuanvideo,
  title   = {{HunyuanVideo}: A Systematic Framework For Large Video Generative Models},
  author  = {Weijie Kong and Qi Tian and Zijian Zhang and Rox Min and Zuozhuo Dai and Jin Zhou and others},
  journal = {arXiv preprint arXiv:2412.03603},
  year    = {2024}
}

@article{wan2025wan,
  title   = {Wan: Open and Advanced Large-Scale Video Generative Models},
  author  = {{Team Wan} and Ang Wang and Baole Ai and Bin Wen and Chaojie Mao and Chen-Wei Xie and others},
  journal = {arXiv preprint arXiv:2503.20314},
  year    = {2025}
}

@inproceedings{bansal2024videophy,
  title   = {{VideoPhy}: Evaluating Physical Commonsense for Video Generation},
  author  = {Hritik Bansal and Zongyu Lin and Tianyi Xie and Zeshun Zong and Michal Yarom and Yonatan Bitton and others},
  booktitle= {International Conference on Learning Representations},
  year    = {2025}
}

@article{ji2025physmaster,
  title   = {{PhysMaster}: Mastering Physical Representation for Video Generation via Reinforcement Learning},
  author  = {Sihui Ji and Xi Chen and Xin Tao and Pengfei Wan and Hengshuang Zhao},
  journal = {arXiv preprint arXiv:2510.13809},
  year    = {2025}
}

@article{zhang2026physisforcing,
  title   = {{PhysisForcing}: Physics Reinforced World Simulator for Robotic Manipulation},
  author  = {Peiwen Zhang and Yufan Deng and Shangkun Sun and Juncheng Ma and Duomin Wang and Jonas Du and others},
  journal = {arXiv preprint arXiv:2606.28128},
  year    = {2026}
}

@inproceedings{han2026physics,
  title   = {Physics in 2-Steps: Locking Motion Priors Before Visual Refinement Erases Them},
  author  = {Woojung Han and Seil Kang and Youngjun Jun and Min-Hung Chen and Fu-En Yang and Seong Jae Hwang},
  booktitle= {International Conference on Machine Learning},
  year    = {2026}
}

@article{li2026video,
  title   = {Why Do Video Diffusion Models Violate Physics? Unveiling the Flaws in Attention Mechanisms},
  author  = {Yueyan Li and Haibo Wang and Caixia Yuan and Xiaojie Wang},
  journal = {arXiv preprint arXiv:2609.23658},
  year    = {2026}
}

@inproceedings{li2025pisa,
  title   = {{PISA Experiments}: Exploring Physics Post-Training for Video Diffusion Models by Watching Stuff Drop},
  author  = {Chenyu Li and Oscar Michel and Xichen Pan and Sainan Liu and Mike Roberts and Saining Xie},
  booktitle= {International Conference on Machine Learning},
  year    = {2025}
}

@article{xiong2026physalign,
  title   = {{PhysAlign}: Physics-Coherent Image-to-Video Generation through Feature and {3D} Representation Alignment},
  author  = {Zhexiao Xiong and Yizhi Song and Liu He and Wei Xiong and Yu Yuan and Feng Qiao and Nathan Jacobs},
  journal = {arXiv preprint arXiv:2603.13770},
  year    = {2026}
}

@inproceedings{gillman2025force,
  title   = {{Force Prompting}: Video Generation Models Can Learn and Generalize Physics-based Control Signals},
  author  = {Nate Gillman and Charles Herrmann and Michael Freeman and Daksh Aggarwal and Evan Luo and Deqing Sun and Chen Sun},
  booktitle= {Advances in Neural Information Processing Systems},
  year    = {2025}
}

@article{le2025about,
  title   = {What about gravity in video generation? Post-Training {Newton}'s Laws with Verifiable Rewards},
  author  = {Minh-Quan Le and Yuanzhi Zhu and Vicky Kalogeiton and Dimitris Samaras},
  journal = {arXiv preprint arXiv:2512.00425},
  year    = {2025}
}

@inproceedings{zhang2025videorepa,
  title   = {{VideoREPA}: Learning Physics for Video Generation through Relational Alignment with Foundation Models},
  author  = {Xiangdong Zhang and Jiaqi Liao and Shaofeng Zhang and Fanqing Meng and Xiangpeng Wan and Junchi Yan and Yu Cheng},
  booktitle= {Advances in Neural Information Processing Systems},
  year    = {2025}
}

@inproceedings{wang2025wisa,
  title   = {{WISA}: World Simulator Assistant for Physics-Aware Text-to-Video Generation},
  author  = {Jing Wang and Ao Ma and Ke Cao and Jun Zheng and Zhanjie Zhang and Jiasong Feng and others},
  booktitle= {Advances in Neural Information Processing Systems},
  year    = {2025}
}

@inproceedings{wang2025prophy,
  title   = {{ProPhy}: Progressive Physical Alignment for Dynamic World Simulation},
  author  = {Zijun Wang and Panwen Hu and Jing Wang and Terry Jingchen Zhang and Yuhao Cheng and Long Chen and others},
  booktitle= {Proceedings of the IEEE/CVF Conference on Computer Vision and Pattern Recognition},
  year    = {2026}
}

@inproceedings{gillman2026goal,
  title   = {{Goal Force}: Teaching Video Models To Accomplish Physics-Conditioned Goals},
  author  = {Nate Gillman and Yinghua Zhou and Zitian Tang and Evan Luo and Arjan Chakravarthy and Daksh Aggarwal and others},
  booktitle= {Proceedings of the IEEE/CVF Conference on Computer Vision and Pattern Recognition},
  year    = {2026}
}

@inproceedings{zhang2024physdreamer,
  title   = {{PhysDreamer}: Physics-Based Interaction with {3D} Objects via Video Generation},
  author  = {Tianyuan Zhang and Hong-Xing Yu and Rundi Wu and Brandon Y. Feng and Changxi Zheng and Noah Snavely and Jiajun Wu and William T. Freeman},
  booktitle= {European Conference on Computer Vision},
  year    = {2024}
}

@inproceedings{yuan2025newtongen,
  title   = {{NewtonGen}: Physics-Consistent and Controllable Text-to-Video Generation via Neural {Newtonian} Dynamics},
  author  = {Yu Yuan and Xijun Wang and Tharindu Wickremasinghe and Zeeshan Nadir and Bole Ma and Stanley H. Chan},
  booktitle= {International Conference on Learning Representations},
  year    = {2026}
}

@inproceedings{chefer2025videojam,
  title   = {{VideoJAM}: Joint Appearance-Motion Representations for Enhanced Motion Generation in Video Models},
  author  = {Hila Chefer and Uriel Singer and Amit Zohar and Yuval Kirstain and Adam Polyak and Yaniv Taigman and Lior Wolf and Shelly Sheynin},
  booktitle= {International Conference on Machine Learning},
  year    = {2025}
}

@article{li2026explicit,
  title   = {Learning Explicit Physical Parameter Control and Benchmarking for Video Generation},
  author  = {Yanxun Li and Hao Wen and Bingze Song and Jiashu Zhu and Aiming Hao and Chubin Chen and others},
  journal = {arXiv preprint arXiv:2607.18924},
  year    = {2026}
}

@article{xu2026motion,
  title   = {{Motion Forcing}: A Decoupled Framework for Robust Video Generation in Motion Dynamics},
  author  = {Tianshuo Xu and Zhifei Chen and Leyi Wu and Hao Lu and Ying-cong Chen},
  journal = {arXiv preprint arXiv:2603.10408},
  year    = {2026}
}

@inproceedings{xue2024phyt2v,
  title   = {{PhyT2V}: {LLM-Guided} Iterative Self-Refinement for Physics-Grounded Text-to-Video Generation},
  author  = {Qiyao Xue and Xiangyu Yin and Boyuan Yang and Wei Gao},
  booktitle= {Proceedings of the IEEE/CVF Conference on Computer Vision and Pattern Recognition},
  year    = {2025}
}

@inproceedings{wang2026chain,
  title   = {Chain of Event-Centric Causal Thought for Physically Plausible Video Generation},
  author  = {Zixuan Wang and Yixin Hu and Haolan Wang and Feng Chen and Yan Liu and Wen Li and Yinjie Lei},
  booktitle= {Proceedings of the IEEE/CVF Conference on Computer Vision and Pattern Recognition},
  year    = {2026}
}

@inproceedings{liu2024physgen,
  title   = {{PhysGen}: Rigid-Body Physics-Grounded Image-to-Video Generation},
  author  = {Shaowei Liu and Zhongzheng Ren and Saurabh Gupta and Shenlong Wang},
  booktitle= {European Conference on Computer Vision},
  year    = {2024}
}

@inproceedings{wang2025physctrl,
  title   = {{PhysCtrl}: Generative Physics for Controllable and Physics-Grounded Video Generation},
  author  = {Chen Wang and Chuhao Chen and Yiming Huang and Zhiyang Dou and Yuan Liu and Jiatao Gu and Lingjie Liu},
  booktitle= {Advances in Neural Information Processing Systems},
  year    = {2025}
}

@inproceedings{shen2026phantom,
  title   = {Phantom: Physics-Infused Video Generation via Joint Modeling of Visual and Latent Physical Dynamics},
  author  = {Ying Shen and Jerry Xiong and Tianjiao Yu and Ismini Lourentzou},
  booktitle= {Proceedings of the IEEE/CVF Conference on Computer Vision and Pattern Recognition},
  year    = {2026}
}

@article{zhang2026physrvg,
  title   = {{PhysRVG}: Physics-Aware Unified Reinforcement Learning for Video Generative Models},
  author  = {Qiyuan Zhang and Biao Gong and Shuai Tan and Zheng Zhang and Yujun Shen and Xing Zhu and others},
  journal = {arXiv preprint arXiv:2601.11087},
  year    = {2026}
}

@article{zheng2026fluidgen,
  title   = {{FluidGen}: Physics-Aware Fluid Video Generation via Motion-Guided Post-Training},
  author  = {Yang Zheng and Zizhang Li and Boyang Deng and Jan Ackermann and Lei Shu and Yinghao Xu and others},
  journal = {arXiv preprint arXiv:2610.25660},
  year    = {2026}
}

@article{guo2026xwam,
  title   = {Unified {4D} World Action Modeling from Video Priors with Asynchronous Denoising},
  author  = {Jun Guo and Qiwei Li and Peiyan Li and Zilong Chen and Nan Sun and Yifei Su and others},
  journal = {arXiv preprint arXiv:2604.26694},
  year    = {2026}
}

@inproceedings{geng2024motion,
  title   = {{Motion Prompting}: Controlling Video Generation with Motion Trajectories},
  author  = {Daniel Geng and Charles Herrmann and Junhwa Hur and Forrester Cole and Serena Zhang and Tobias Pfaff and others},
  booktitle= {Proceedings of the IEEE/CVF Conference on Computer Vision and Pattern Recognition},
  year    = {2025}
}

@article{chen2026physstream,
  title   = {{PhysStream}: Streaming Physics-Grounded Video Generation with Structured Scene Memory and Fine-Grained Motion Control},
  author  = {Chuhao Chen and Peter Wonka and Chaoyang Wang and Chen Wang and Qiao Feng and Sergey Tulyakov and Lingjie Liu},
  journal = {arXiv preprint arXiv:2609.17521},
  year    = {2026}
}

@inproceedings{chen2025physgen3d,
  title   = {{PhysGen3D}: Crafting a Miniature Interactive World from a Single Image},
  author  = {Boyuan Chen and Hanxiao Jiang and Shaowei Liu and Saurabh Gupta and Yunzhu Li and Hao Zhao and Shenlong Wang},
  booktitle= {Proceedings of the IEEE/CVF Conference on Computer Vision and Pattern Recognition},
  year    = {2025}
}

@inproceedings{li2025wonderplay,
  title   = {{WonderPlay}: Dynamic {3D} Scene Generation from a Single Image and Actions},
  author  = {Zizhang Li and Hong-Xing Yu and Wei Liu and Yin Yang and Charles Herrmann and Gordon Wetzstein and Jiajun Wu},
  booktitle= {Proceedings of the IEEE/CVF International Conference on Computer Vision},
  year    = {2025}
}

@article{liu2026realwonder,
  title   = {{RealWonder}: Real-Time Physical Action-Conditioned Video Generation},
  author  = {Wei Liu and Ziyu Chen and Zizhang Li and Yue Wang and Hong-Xing Yu and Jiajun Wu},
  journal = {arXiv preprint arXiv:2603.05449},
  year    = {2026}
}

@article{shang2026phizero,
  title   = {{PhiZero}: A World Model Built Around Physical Language},
  author  = {Shuyao Shang and Yuqi Wang and Ruopeng Gao and Xu Chen and Tieniu Tan and Lue Fan and Zhaoxiang Zhang},
  journal = {arXiv preprint arXiv:2607.28624},
  year    = {2026}
}

@inproceedings{lian2023llm,
  title   = {{LLM}-grounded Video Diffusion Models},
  author  = {Long Lian and Baifeng Shi and Adam Yala and Trevor Darrell and Boyi Li},
  booktitle= {International Conference on Learning Representations},
  year    = {2024}
}

@inproceedings{lv2023gpt4motion,
  title   = {{GPT4Motion}: Scripting Physical Motions in Text-to-Video Generation via {Blender}-Oriented {GPT} Planning},
  author  = {Jiaxi Lv and Yi Huang and Mingfu Yan and Jiancheng Huang and Jianzhuang Liu and Yifan Liu and others},
  booktitle= {Proceedings of the IEEE/CVF Conference on Computer Vision and Pattern Recognition Workshops},
  year    = {2024}
}

@article{lee2026motimotion,
  title   = {{MotiMotion}: Motion-Controlled Video Generation with Visual Reasoning},
  author  = {Lee, Hsin-Ying and Hanwen Jiang and Yiqun Mei and Jing Shi and Ming-Hsuan Yang and Zhixin Shu},
  journal = {arXiv preprint arXiv:2605.22818},
  year    = {2026}
}

@inproceedings{meng2021sdedit,
  title   = {{SDEdit}: Guided Image Synthesis and Editing with Stochastic Differential Equations},
  author  = {Chenlin Meng and Yutong He and Yang Song and Jiaming Song and Jiajun Wu and Jun-Yan Zhu and Stefano Ermon},
  booktitle= {International Conference on Learning Representations},
  year    = {2022}
}

@inproceedings{burgert2025go,
  title   = {{Go-with-the-Flow}: Motion-Controllable Video Diffusion Models Using Real-Time Warped Noise},
  author  = {Ryan Burgert and Yuancheng Xu and Wenqi Xian and Oliver Pilarski and Pascal Clausen and Mingming He and others},
  booktitle= {Proceedings of the IEEE/CVF Conference on Computer Vision and Pattern Recognition},
  year    = {2025}
}

@article{jain2026rigidbench,
  title   = {{RigidBench}: Evaluating Rigid-Body Physics in Video Generation Models},
  author  = {Jain, Swarnim and Wu, Shangzhe},
  journal = {arXiv preprint arXiv:2608.15555},
  year    = {2026}
}

@misc{genesis2024,
  title        = {Genesis: A Generative and Universal Physics Engine for Robotics and Beyond},
  author       = {{Genesis Authors}},
  year         = {2024},
  howpublished = {\url{https://github.com/Genesis-Embodied-AI/Genesis}}
}

@misc{blender2024,
  title        = {Blender: A {3D} Modelling and Rendering Package},
  author       = {{Blender Online Community}},
  organization = {Blender Foundation},
  year         = {2024},
  howpublished = {\url{https://www.blender.org}}
}

@inproceedings{ravi2024sam2,
  title={{SAM} 2: {Segment Anything} in Images and Videos},
  author={Ravi, Nikhila and Gabeur, Valentin and Hu, Yuan-Ting and Hu, Ronghang and Ryali, Chaitanya and Ma, Tengyu and Khedr, Haitham and R{\"a}dle, Roman and Rolland, Chloe and Gustafson, Laura and others},
  booktitle={International Conference on Learning Representations},
  year={2025}
}

@inproceedings{hu2022lora,
  title={{LoRA}: Low-Rank Adaptation of Large Language Models},
  author={Hu, Edward J. and Shen, Yelong and Wallis, Phillip and Allen-Zhu, Zeyuan and Li, Yuanzhi and Wang, Shean and Wang, Lu and Chen, Weizhu},
  booktitle={International Conference on Learning Representations},
  year={2022}
}

@inproceedings{lipman2023flow,
  title={Flow Matching for Generative Modeling},
  author={Lipman, Yaron and Chen, Ricky T. Q. and Ben-Hamu, Heli and Nickel, Maximilian and Le, Matt},
  booktitle={International Conference on Learning Representations},
  year={2023}
}

@inproceedings{liu2023flow,
  title={Flow Straight and Fast: Learning to Generate and Transfer Data with Rectified Flow},
  author={Liu, Xingchao and Gong, Chengyue and Liu, Qiang},
  booktitle={International Conference on Learning Representations},
  year={2023}
}

@article{weiszfeld1937point,
  title={Sur le point pour lequel la somme des distances de $n$ points donn{\'e}s est minimum},
  author={Weiszfeld, Endre},
  journal={Tohoku Mathematical Journal},
  volume={43},
  pages={355--386},
  year={1937}
}

@inproceedings{ke2024repurposing,
  title={Repurposing Diffusion-Based Image Generators for Monocular Depth Estimation},
  author={Ke, Bingxin and Obukhov, Anton and Huang, Shengyu and Metzger, Nando and Daudt, Rodrigo Caye and Schindler, Konrad},
  booktitle={Proceedings of the IEEE/CVF Conference on Computer Vision and Pattern Recognition},
  year={2024}
}

@inproceedings{hu2024depthcrafter,
  title={{DepthCrafter}: Generating Consistent Long Depth Sequences for Open-world Videos},
  author={Hu, Wenbo and Gao, Xiangjun and Li, Xiaoyu and Zhao, Sijie and Cun, Xiaodong and Zhang, Yong and Quan, Long and Shan, Ying},
  booktitle={Proceedings of the IEEE/CVF Conference on Computer Vision and Pattern Recognition},
  year={2025}
}

@article{gabeur2026image,
  title={Image Generators are Generalist Vision Learners},
  author={Gabeur, Valentin and Long, Shangbang and Peng, Songyou and Voigtlaender, Paul and Sun, Shuyang and Bao, Yanan and others},
  journal={arXiv preprint arXiv:2604.20329},
  year={2026}
}

@article{wiedemer2025video,
  title={Video models are zero-shot learners and reasoners},
  author={Wiedemer, Thadd{\"a}us and Li, Yuxuan and Vicol, Paul and Gu, Shixiang Shane and Matarese, Nick and Swersky, Kevin and Kim, Been and Jaini, Priyank and Geirhos, Robert},
  journal={arXiv preprint arXiv:2509.20328},
  year={2025}
}

@article{huang2024vbenchpp,
  title   = {{VBench++}: Comprehensive and Versatile Benchmark Suite for Video Generative Models},
  author  = {Huang, Ziqi and Zhang, Fan and Xu, Xiaojie and He, Yinan and others},
  journal = {arXiv preprint arXiv:2411.13503},
  year    = {2024}
}

@inproceedings{zhao2023unipc,
  title     = {{UniPC}: A Unified Predictor-Corrector Framework for Fast Sampling of Diffusion Models},
  author    = {Zhao, Wenliang and Bai, Lujia and Rao, Yongming and Zhou, Jie and Lu, Jiwen},
  booktitle = {Advances in Neural Information Processing Systems},
  year      = {2023}
}

@inproceedings{loshchilov2019decoupled,
  title     = {Decoupled Weight Decay Regularization},
  author    = {Loshchilov, Ilya and Hutter, Frank},
  booktitle = {International Conference on Learning Representations},
  year      = {2019}
}

@article{nvidia2026cosmos3,
  title   = {Cosmos 3: Omnimodal World Models for Physical {AI}},
  author  = {{NVIDIA}},
  journal = {arXiv preprint arXiv:2606.02800},
  year    = {2026}
}

@article{hacohen2026ltx2,
  title   = {{LTX-2}: Efficient Joint Audio-Visual Foundation Model},
  author  = {HaCohen, Yoav and Brazowski, Benny and Chiprut, Nisan and Bitterman, Yaki and others},
  journal = {arXiv preprint arXiv:2601.03233},
  year    = {2026}
}

@article{wu2025hunyuanvideo15,
  title   = {{HunyuanVideo} 1.5 Technical Report},
  author  = {Wu, Bing and Zou, Chang and Li, Changlin and Huang, Duojun and others},
  journal = {arXiv preprint arXiv:2511.18870},
  year    = {2025}
}

@article{kandinsky2026video,
  title   = {{Kandinsky 6.0 Video}: Foundation Models for Synchronized Video and Audio Generation},
  author  = {{Team Kandinsky} and Agafonova, Julia and Akhmatov, Bulat and Aksyutin, Mikhail and others},
  journal = {arXiv preprint arXiv:2610.05608},
  year    = {2026}
}

@inproceedings{yang2024depthv2,
  title={{Depth Anything V2}},
  author={Yang, Lihe and Kang, Bingyi and Huang, Zilong and Zhao, Zhen and Xu, Xiaogang and Feng, Jiashi and Zhao, Hengshuang},
  booktitle={Advances in Neural Information Processing Systems},
  year={2024}
}

@inproceedings{karaev2024cotracker,
  title={{CoTracker}: It is Better to Track Together},
  author={Karaev, Nikita and Rocco, Ignacio and Graham, Benjamin and Neverova, Natalia and Vedaldi, Andrea and Rupprecht, Christian},
  booktitle={European Conference on Computer Vision},
  year={2024}
}

@inproceedings{li2025megasam,
  title={{MegaSaM}: Accurate, Fast, and Robust Structure and Motion from Casual Dynamic Videos},
  author={Li, Zhengqi and Tucker, Richard and Cole, Forrester and Wang, Qianqian and Jin, Linyi and Ye, Vickie and Kanazawa, Angjoo and Holynski, Aleksander and Snavely, Noah},
  booktitle={Proceedings of the IEEE/CVF Conference on Computer Vision and Pattern Recognition},
  year={2025}
}

@article{yang2026moplan,
  title={Decide Motion Before Pixels: Planning Object Motion for Image-to-Video Generation},
  author={Yang, Ruoliu and Li, Baiang and Lin, Xin and Xiong, Wei and Heide, Felix},
  journal={arXiv preprint arXiv:2612.10531},
  year={2026}
}
}
\clearpage
\appendix
\maketitlesupplementary
\pdfbookmark[1]{Supplementary Material}{supp-material}
\crefalias{section}{appendix}
\crefalias{subsection}{subappendix}
\renewcommand{\theHfigure}{supp.\arabic{figure}}
\setcounter{figure}{0}
\renewcommand{\thefigure}{A\arabic{figure}}
\renewcommand{\theHtable}{supp.\arabic{table}}
\setcounter{table}{0}
\renewcommand{\thetable}{A\arabic{table}}

\renewcommand{\topfraction}{0.95}
\renewcommand{\dbltopfraction}{1.0}
\renewcommand{\textfraction}{0.0}
\renewcommand{\floatpagefraction}{0.85}
\renewcommand{\dblfloatpagefraction}{0.85}
\setcounter{topnumber}{3}
\setcounter{dbltopnumber}{3}
\setlength{\dblfloatsep}{10pt plus 2pt minus 2pt}
\setlength{\dbltextfloatsep}{12pt plus 2pt minus 2pt}
\setlength{\stripsep}{9pt plus 2pt minus 1pt}
\raggedbottom

\section{\dataset Details}
\label{sec:supp_data}

\begin{figure}[htbp]
  \centering
  \includegraphics[width=\linewidth]{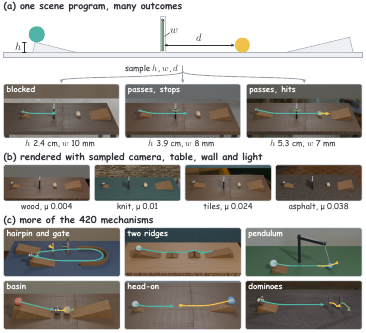}
  \caption{\textbf{Examples from \dataset.}
  (a) One scene program, drawn in side view to scale, and three of its videos, which share camera and table. The program samples the release height $h$, the plate thickness $w$ and the distance $d$ to the cylinder; small changes in $h$ and $w$ change the outcome.
  Lines show the simulated 3D trajectories projected into the first frame.
  (b) Table, wall and lighting are sampled per scene, and the table material sets the rolling friction $\mu$.
  (c) Six other mechanisms.}
  \label{fig:examples}
\end{figure}

\paragraph{Design.}
We designed \dataset around three requirements.
The first frame should carry most of what decides the outcome, so all objects start at rest, the camera shows the whole mechanism and appearance indicates physical properties.
The outcome should be inferred rather than recalled, so small changes to a scene can change what happens.
Every object should be checkable, so each video comes with per-object 3D ground truth.
Each video is made in four steps (\cref{fig:data}). \Cref{fig:examples} shows different outcomes and renderings within one mechanism.

\paragraph{Scene programs.}
The dataset covers 420 mechanisms in 44 families, including single and head-on collisions, crossings and merges, pendulums, hinged plates and gates, basins, ridges, steps, hairpin bends and chains, with one to four moving objects per video.
Each mechanism is a parametric scene program that places balls, blocks, cylinders, pendulums and hinged plates of wood, steel, nylon, glass or rubber on ramps, tracks, steps and basins, or hangs them from frames.
For every scene, the program samples the parameters of its mechanism, such as release heights, gaps, offsets, sizes, plate thicknesses and pendulum angles, together with the table, whose material sets one of four rolling frictions.
Small changes to these parameters are enough to change the outcome: 378 of the 420 mechanisms produce at least two outcomes among their scenes (\cref{fig:examples}(a)).
For training, each mechanism contributes at most 30 scenes, whereas validation and test keep all their scenes.

\paragraph{Simulation.}
Released objects start at rest, on a ramp or, for pendulums, pulled back, and are set in motion by gravity without imposed initial velocities or external pushes.
We simulate the rigid-body dynamics with Genesis~\cite{genesis2024}, with masses set by the materials except where noted below, and record the 3D pose of every object and all contacts at every frame.

\paragraph{Checks, labels and cuts.}
Each rollout is checked: every object must stay on the table and in view, and no non-released object may move before contact.
Its outcome is labeled from the simulated trajectories by a rule defined per mechanism, such as how far a chain reaches, and the clip is cut shortly after all objects come to rest.

\paragraph{Rendering.}
We render the kept frames with Blender Cycles~\cite{blender2024}.
The canonical view looks at the mechanism from the side and slightly above, with its framing fixed per mechanism.
Further views come from a per-mechanism pool of 40 cameras with azimuths between $30^\circ$ and $150^\circ$ from the direction of motion, elevations between $12^\circ$ and $40^\circ$ and focal lengths between 35 and 60\,mm, and almost every training scene and 290 validation scenes also get an off-center view in a furnished room with stationary everyday objects near the image border, giving one to five views per scene.
A view is kept only if every object stays visible throughout the clip.
Since visibility depends on the simulated motion, this selection is not independent of the outcome: in the off-center views, moving objects that start away from the image center mostly move toward it, a cue that a model can learn from \dataset but that need not hold on other data.
Table surface, wall and environment lighting are drawn per scene (\cref{fig:examples}(b)), and stripes on balls and cylinders make rolling visible.
All videos run at 24\,fps, and all models are trained and evaluated at a resolution of $640\times352$.

\paragraph{Annotations and prompts.}
Each video comes with per-object 3D trajectories, contacts, masses, depth and camera parameters, and with a short text prompt generated from the scene specification.
The prompt describes the camera, the room and the arrangement of the objects and names the released objects, but contains no numbers, sizes, distances or words about the result.

\paragraph{Splits and clip length.}
The split into training, validation and test scenes is stratified by outcome within each mechanism.
Since each clip is cut shortly after all objects come to rest, its length correlates with the outcome; all models therefore generate, and are evaluated on, a fixed number of frames.

\paragraph{What the first frame leaves open.}
Starting at rest removes unknown velocities, but one frame does not determine every outcome.
Appearance stands in for physical properties by construction: each of the seven table materials has one of four rolling frictions and each object material has one density, so a model has to learn these links from the data, and they need not hold outside \dataset.
In seven mechanisms, restitution varies without a visual cue, and in one of them also the density of the striking ball.
Small differences in geometry can also be hard to see, especially along the viewing direction, and still change the outcome, as Kang \etal~\cite{kang2024far} also observe.

\section{Experimental Setup}
\label{sec:supp_setup}

\paragraph{Implementation.}
Both base models are adapted with LoRA of rank 64: in Cosmos3-Edge, on the attention and feed-forward projections of the generation branch and on the key and value projections through which visual tokens read the prompt, in all 28 blocks; in Wan2.2-TI2V-5B, on every linear layer of the self-attention, cross-attention and feed-forward layers of all 30 blocks.
First-frame depth targets are computed from the simulated geometry on objects and taken from the rendered depth on the background.
The plan loss is evaluated on 512 cells and 32 frames sampled per clip and the grouping loss on 2,048 sampled cells, while the consensus still pools all cells and all future frames.
The loss weights in \cref{eq:total} are $\lambda_{\text{plan}} = 40$, $\lambda_{\text{grp}} = 1$ and $\lambda_{z} = 10$, which give the three terms comparable magnitudes at initialization.
See \cref{sec:setup} for training and sampling settings.

\par\smallskip
\noindent\begin{minipage}{\linewidth}
  \captionsetup{type=table}
  \centering
  \footnotesize
  \setlength{\tabcolsep}{0pt}
  \renewcommand{\arraystretch}{1.04}
  \begin{tabular}{@{}l@{\hspace{0.65em}}>{\raggedright\arraybackslash}p{0.725\linewidth}@{}}
    \toprule
    \textbf{Symbol} & \textbf{Meaning} \\
    \midrule
    \multicolumn{2}{@{}l}{\textbf{Scene parameters} (\cref{fig:data,fig:examples})} \\
    $h,g,w,d$ & Release height, gap between blocks, plate thickness and distance to the cylinder. \\
    $\mu$ & Rolling friction coefficient of the table. \\
    \addlinespace[2pt]
    \multicolumn{2}{@{}l}{\textbf{Video generation and adaptation} (\cref{eq:factor,eq:fm,eq:lora})} \\
    $I,y$ & First frame and text prompt. \\
    $\Phi,\mathcal{R},\Psi$ & Physicist, fixed renderer and painter. \\
    $\mathcal{P},\mathbf{m}$ & Motion plan and its rendered transport map. \\
    $\mathbf{x},\mathbf{x}^0$ & Video latent and clean first-frame latent. \\
    $F,\mathbf{x}^{1:F},\mathbf{x}^{1:F}_t$ & Number of future latent frames, clean future latents and their noisy versions at level $t$. \\
    $t,\tau$ & Diffusion noise level and video frame index. \\
    $\boldsymbol{\epsilon},f$ & Standard Gaussian noise and flow predictor. \\
    $\mathcal{T}_0,\mathcal{T}_v$ & Clean first-frame and noisy future tokens. \\
    $\mathbf{h},\mathbf{h}',W$ & Input and output features and frozen weights. \\
    $r,A_r,B_r$ & Active role and its two trainable LoRA matrices. \\
    \addlinespace[2pt]
    \multicolumn{2}{@{}l}{\textbf{Motion planning} (\cref{eq:proposal,eq:group,eq:plan})} \\
    $c,j,k$ & Cell receiving a proposal, cell making it and index over all cells in the normalization. \\
    $\mathbf{p}_c,\mathbf{e}_c,z_c$ & Initial center, identity code and depth of cell $c$. \\
    $\boldsymbol{\Delta}_c(\tau),J_c(\tau)$ & Cell displacement and affine matrix at frame $\tau$. \\
    $\mathbf{v}_{j\to c}(\tau),\mathbf{v}_{j\to c}$ & Displacement at frame $\tau$ and full trajectory proposed by cell $j$ for cell $c$. \\
    $w_{cj}$ & Weight assigned by $c$ to the proposal from $j$. \\
    $\boldsymbol{\mu},\bar{\boldsymbol{\Delta}}_c$ & Candidate and consensus trajectories for $c$. \\
    \addlinespace[2pt]
    \multicolumn{2}{@{}l}{\textbf{Rendering and conditioning} (\cref{eq:render,eq:inject})} \\
    $q,\mathbf{p}_q,\pi$ & Target cell, its center and position-to-cell map. \\
    $\bar{\boldsymbol{\Delta}}^{uv}_c,\bar{\Delta}^{z}_c$ & Image-plane and depth components of $\bar{\boldsymbol{\Delta}}_c$. \\
    $c^\star_\tau(q),c^\star$ & Frontmost source cell at $q$ in frame $\tau$. \\
    $E_{\mathbf{m}}$ & Patch embedding of the transport map. \\
    \addlinespace[2pt]
    \multicolumn{2}{@{}l}{\textbf{Supervision and objectives} (\cref{eq:phys,eq:total,eq:overall})} \\
    $z_c^*,\boldsymbol{\Delta}_c^*(\tau)$ & Reference depth and simulated displacement. \\
    $\mathcal{S},\mathcal{O}_c$ & All first-frame cells and those in $c$'s true group. \\
    $\mathbf{u}_c,\mathbf{w}_c$ & Target and predicted grouping distributions. \\
    $\mathcal{L}_{\text{plan}},\mathcal{L}_{\text{grp}},\mathcal{L}_{z}$ & Trajectory, grouping and depth losses. \\
    $\lambda_{\text{plan}},\lambda_{\text{grp}},\lambda_z$ & Weights of these losses in the same order. \\
    $\mathcal{L}_{\Phi},\mathcal{L}_{\text{FM}},\mathcal{L}$ & Physicist loss, flow-matching loss and total loss. \\
    \addlinespace[2pt]
    \multicolumn{2}{@{}l}{\textbf{Mathematical conventions}} \\
    $\mathcal{N}(\mathbf{0},\mathbf{I}),\mathcal{U}$ & Standard Gaussian and uniform distributions. \\
    $\mathbb{E},\mathrm{KL}$ & Expectation and Kullback--Leibler divergence. \\
    $\|\cdot\|_1,\|\cdot\|_2,|\cdot|$ & $\ell_1$ and $\ell_2$ norms, absolute value or set size. \\
    \addlinespace[2pt]
    \multicolumn{2}{@{}l}{\textbf{Collision outcomes} (\cref{sec:setup})} \\
    Move$_{\text{dir}}$ & Fraction of reference movers that move within $60^\circ$ of their simulated direction. \\
    BAcc$_{\text{dir}}$ & Mean of Move$_{\text{dir}}$ and the fraction of stationary objects correctly predicted to remain at rest. \\
    \bottomrule
  \end{tabular}
  \caption{\textbf{Notation used throughout the paper.} In \cref{fig:method}(c), $e$, $z$ and $\Delta(\tau)$ omit the cell index. \Cref{sec:setup,sec:supp_metrics} define the other evaluation metrics.}
  \label{tab:notation}
\end{minipage}\par

  \section{Qualitative Results}
  \label{sec:supp_quali}
  \Cref{fig:quali_main,fig:quali} show twelve \dataset examples from non-canonical views. Every scored object matches the reference motion state, and movers satisfy the $60^\circ$ direction criterion. \Cref{fig:rigid_main,fig:rigid_quali} show eight RigidBench examples spanning opposing ramps and collisions with objects at the foot of a ramp.

\onecolumn
  \begingroup
  \captionsetup{type=figure}
  {\centering\qualipanel[0.86]{2}\par}
  \caption{\textbf{Videos generated by \method on the \dataset benchmark.}
  Eight Cosmos3-Edge examples. Each row shows the input, three generated frames and the simulation at the last displayed frame, with a shared crop.}
  \label{fig:quali}
  \endgroup

  \smallskip
  \begingroup
  \captionsetup{type=figure}
  {\centering\qualipanel[0.86]{4}\par}
  \caption{\textbf{Videos generated by \method on RigidBench.}
  Six Wan2.2-TI2V-5B examples. The top three rows show opposing ramps. The bottom three show objects downstream of a single ramp. The last column shows the simulation at frame 48.}
  \label{fig:rigid_quali}
  \endgroup

\onecolumn

\section{Additional Motion, Geometry and \mbox{Appearance} Metrics}

\label{sec:supp_metrics}

{\small
We evaluate generated videos with 14 metrics. The three motion-region IoUs and RGB MSE follow Physics-IQ~\cite{motamed2025generative}. The other ten follow RigidBench~\cite{jain2026rigidbench}. On \dataset, all 514 videos per model are evaluated at $640\times352$. Motion-region IoUs and RGB MSE use 121 frames, and the other metrics use the first 49 frames with simulation masks and depth. On RigidBench, all metrics use 49 frames.\par}

\smallskip

\noindent\begin{minipage}{\textwidth}
  \captionsetup{type=table}
  \centering
  \footnotesize
  \setlength{\tabcolsep}{4.0pt}
  \renewcommand{\arraystretch}{0.86}
  \begin{adjustbox}{max width=\linewidth}
  \begin{tabular}{l cccccccc}
    \toprule
    Method & \shortstack{Spatial\\IoU $\uparrow$} & \shortstack{Spatiotemporal\\IoU $\uparrow$} & \shortstack{Weighted spatial\\IoU $\uparrow$} & \shortstack{Mask\\IoU $\uparrow$} & L2 $\downarrow$ & Chamfer $\downarrow$ & ATE $\downarrow$ & ATE3D $\downarrow$ \\
    \midrule
    \rowcolor{TableSectionBg}
    \multicolumn{9}{l}{\emph{Zero-shot}} \\
    Cosmos3-Edge & 0.057 & \textbf{0.481} & 0.035 & \textbf{0.415} & 0.128 & 0.219 & 0.115 & 0.746 \\
    Wan2.2-TI2V-5B & 0.027 & 0.059 & 0.010 & 0.234 & 0.153 & 0.259 & 0.126 & 1.200 \\
    HunyuanVideo-1.5 & \textbf{0.350} & 0.111 & \textbf{0.186} & 0.396 & \textbf{0.089} & \textbf{0.141} & \textbf{0.080} & \textbf{0.542} \\
    LTX-2.5 & 0.092 & 0.096 & 0.055 & 0.331 & 0.112 & 0.183 & 0.102 & 0.725 \\
    Kandinsky 6.0 Lite & 0.078 & 0.086 & 0.045 & 0.203 & 0.225 & 0.395 & 0.185 & 1.487 \\
    \midrule
    \rowcolor{TableSectionBg}
    \multicolumn{9}{l}{\emph{Trained from Cosmos3-Edge}} \\
    Standard fine-tuning & 0.499 & 0.579 & 0.364 & 0.506 & 0.040 & 0.053 & 0.039 & 0.320 \\
    VideoREPA & 0.481 & 0.578 & 0.348 & 0.493 & 0.042 & 0.056 & 0.039 & 0.327 \\
    PhysisForcing & 0.479 & 0.570 & 0.345 & 0.496 & 0.042 & 0.054 & 0.039 & 0.329 \\
    Force Prompting & 0.350 & 0.532 & 0.232 & 0.441 & 0.059 & 0.085 & 0.048 & 0.421 \\
    Goal Force, direct & 0.403 & 0.561 & 0.277 & 0.475 & 0.049 & 0.068 & 0.043 & 0.369 \\
    Goal Force, goal & 0.404 & 0.557 & 0.278 & 0.463 & 0.052 & 0.073 & 0.044 & 0.387 \\
    \method (ours) & \textbf{0.625} & \textbf{0.646} & \textbf{0.493} & \textbf{0.631} & \textbf{0.017} & \textbf{0.013} & \textbf{0.019} & \textbf{0.228} \\
    \midrule
    \rowcolor{TableSectionBg}
    \multicolumn{9}{l}{\emph{Trained from Wan2.2-TI2V-5B}} \\
    Standard fine-tuning & 0.400 & 0.599 & 0.277 & 0.481 & 0.052 & 0.074 & 0.048 & 0.373 \\
    VideoREPA & 0.482 & 0.484 & 0.332 & 0.463 & 0.049 & 0.066 & 0.045 & 0.351 \\
    PhysisForcing & 0.519 & 0.569 & 0.377 & 0.497 & 0.041 & 0.053 & 0.039 & 0.319 \\
    Force Prompting & 0.420 & 0.561 & 0.285 & 0.443 & 0.057 & 0.082 & 0.047 & 0.392 \\
    Goal Force, direct & 0.408 & 0.567 & 0.269 & 0.439 & 0.060 & 0.088 & 0.051 & 0.416 \\
    Goal Force, goal & 0.415 & 0.571 & 0.276 & 0.431 & 0.061 & 0.089 & 0.052 & 0.414 \\
    \method (ours) & \textbf{0.646} & \textbf{0.657} & \textbf{0.517} & \textbf{0.650} & \textbf{0.015} & \textbf{0.012} & \textbf{0.019} & \textbf{0.224} \\
    \midrule
    \rowcolor{TableSectionBg}
    \multicolumn{9}{l}{\emph{Ablations (Cosmos3-Edge)}} \\
    \quad + high-noise training & 0.557 & 0.606 & 0.419 & 0.545 & 0.030 & 0.034 & 0.029 & 0.273 \\
    \quad + moving-region loss weight & 0.508 & 0.547 & 0.370 & 0.479 & 0.047 & 0.063 & 0.044 & 0.334 \\
    \quad + physics losses, no plan & 0.317 & 0.512 & 0.207 & 0.398 & 0.075 & 0.115 & 0.056 & 0.469 \\
    \bottomrule
  \end{tabular}
  \end{adjustbox}
  \caption{\textbf{Motion overlap and geometry on \dataset.} Bold marks the best value within each block of zero-shot models or of models trained from the same base model, including ties; ablation rows are not marked.}
  \label{tab:own_geometry}
\end{minipage}\par

\smallskip

\noindent\begin{minipage}[t]{0.64\textwidth}
  \vspace{0pt}
  \captionsetup{type=table}
  \centering
  \footnotesize
  \setlength{\tabcolsep}{2.5pt}
  \renewcommand{\arraystretch}{0.86}
  \begin{adjustbox}{max width=\linewidth}
  \begin{tabular}{l cccccc}
    \toprule
    Method & SI-MSE $\downarrow$ & LPIPS $\downarrow$ & SSIM $\uparrow$ & RGB MSE $\downarrow$ & ID drift $\downarrow$ & BG drift $\downarrow$ \\
    \midrule
    \rowcolor{TableSectionBg}
    \multicolumn{7}{l}{\emph{Zero-shot}} \\
    Cosmos3-Edge & 0.0066 & 0.145 & 0.940 & 0.0020 & 0.361 & 0.0018 \\
    Wan2.2-TI2V-5B & 0.0403 & 0.310 & 0.841 & 0.0182 & 0.478 & 0.0061 \\
    HunyuanVideo-1.5 & \textbf{0.0062} & \textbf{0.089} & \textbf{0.947} & \textbf{0.0012} & \textbf{0.334} & \textbf{0.0012} \\
    LTX-2.5 & 0.0216 & 0.198 & 0.890 & 0.0106 & 0.354 & 0.0090 \\
    Kandinsky 6.0 Lite & 0.0454 & 0.306 & 0.883 & 0.0107 & 0.445 & 0.0099 \\
    \midrule
    \rowcolor{TableSectionBg}
    \multicolumn{7}{l}{\emph{Trained from Cosmos3-Edge}} \\
    Standard fine-tuning & 0.0056 & 0.103 & 0.934 & 0.0006 & 0.382 & \textbf{0.0011} \\
    VideoREPA & 0.0054 & 0.104 & 0.934 & 0.0006 & 0.390 & 0.0012 \\
    PhysisForcing & \textbf{0.0053} & 0.104 & 0.934 & 0.0006 & 0.389 & 0.0012 \\
    Force Prompting & 0.0054 & 0.107 & 0.933 & 0.0006 & 0.425 & 0.0012 \\
    Goal Force, direct & 0.0055 & 0.107 & 0.934 & 0.0006 & 0.418 & 0.0012 \\
    Goal Force, goal & 0.0055 & 0.108 & 0.934 & 0.0006 & 0.423 & 0.0012 \\
    \method (ours) & 0.0057 & \textbf{0.100} & \textbf{0.935} & \textbf{0.0005} & \textbf{0.366} & 0.0012 \\
    \midrule
    \rowcolor{TableSectionBg}
    \multicolumn{7}{l}{\emph{Trained from Wan2.2-TI2V-5B}} \\
    Standard fine-tuning & \textbf{0.0053} & 0.088 & 0.969 & 0.0003 & 0.377 & \textbf{0.0012} \\
    VideoREPA & 0.0054 & 0.089 & 0.968 & 0.0003 & 0.395 & 0.0013 \\
    PhysisForcing & 0.0057 & 0.087 & 0.969 & 0.0003 & 0.381 & \textbf{0.0012} \\
    Force Prompting & 0.0054 & 0.092 & 0.968 & 0.0003 & 0.415 & 0.0013 \\
    Goal Force, direct & 0.0060 & 0.093 & 0.966 & 0.0004 & 0.420 & 0.0013 \\
    Goal Force, goal & 0.0059 & 0.094 & 0.966 & 0.0004 & 0.428 & 0.0013 \\
    \method (ours) & 0.0056 & \textbf{0.084} & \textbf{0.970} & \textbf{0.0002} & \textbf{0.351} & \textbf{0.0012} \\
    \midrule
    \rowcolor{TableSectionBg}
    \multicolumn{7}{l}{\emph{Ablations (Cosmos3-Edge)}} \\
    \quad + high-noise training & 0.0058 & 0.103 & 0.934 & 0.0006 & 0.386 & 0.0012 \\
    \quad + moving-region loss weight & 0.0053 & 0.106 & 0.934 & 0.0006 & 0.390 & 0.0012 \\
    \quad + physics losses, no plan & 0.0056 & 0.110 & 0.933 & 0.0007 & 0.453 & 0.0012 \\
    \bottomrule
  \end{tabular}
  \end{adjustbox}
  \caption{\textbf{Depth, appearance and stability on \dataset.} Bold marks the best value within each block of zero-shot models or of models trained from the same base model, including ties; ablation rows are not marked.}
  \label{tab:own_appearance}
\end{minipage}\hfill
\begin{minipage}[t]{0.34\textwidth}
  \vspace{0pt}
  \small
  \noindent\textbf{Collision outcomes and object paths.}
  In the mixed chain in \cref{fig:quali_main}, the last block stays at rest. A video in which it also slides could look nearly identical while predicting a different outcome.
  Whole-frame SSIM differs by just 0.001 between \method and standard fine-tuning on each backbone. Yet the 2D trajectory error falls from 0.039 to 0.019 on Cosmos3-Edge and from 0.048 to 0.019 on Wan2.2-TI2V-5B (\cref{tab:own_geometry,tab:own_appearance}).

  \smallskip
  \noindent\textbf{Explicit planning preserves both motion and rest.}
  On Cosmos3-Edge, \method moves 80.2\% of reference movers within the direction tolerance, close to 81.1\% for moving-region weighting (\cref{tab:ablation}).
  Among objects that should stay still, \method keeps about 86\% at rest, compared with about 42\% for the weighted model.
  This accounts for the gap in direction-aware balanced accuracy, 83.2\% versus 61.6\%. The predicted moving regions also overlap the reference more closely with \method, reaching a spatial IoU of 0.625 compared with 0.508 (\cref{tab:own_geometry}).
\end{minipage}\par

\clearpage

\paragraph{Metric definitions.}
Spatial, spatiotemporal and weighted spatial IoU measure the overlap of the regions that move, and mask IoU the overlap of the object masks.
L2 and Chamfer measure localization and mask geometry; ATE and ATE3D measure 2D and 3D trajectory error.
SI-MSE measures scale-invariant depth error; LPIPS, SSIM and RGB MSE measure appearance similarity; and ID drift and BG drift measure identity and background stability.
Higher is better for IoUs and SSIM, lower for all others.

\smallskip

\noindent\begin{minipage}{\textwidth}
  \captionsetup{type=table}
  \centering
  \footnotesize
  \setlength{\tabcolsep}{4.0pt}
  \renewcommand{\arraystretch}{0.98}
  \begin{adjustbox}{max width=\linewidth}
  \begin{tabular}{l cccccccc}
    \toprule
    Method & \shortstack{Spatial\\IoU $\uparrow$} & \shortstack{Spatiotemporal\\IoU $\uparrow$} & \shortstack{Weighted spatial\\IoU $\uparrow$} & \shortstack{Mask\\IoU $\uparrow$} & L2 $\downarrow$ & Chamfer $\downarrow$ & ATE $\downarrow$ & ATE3D $\downarrow$ \\
    \midrule
    \rowcolor{TableSectionBg}
    \multicolumn{9}{l}{\emph{Cosmos3-Edge}} \\
    Zero-shot & 0.086 & 0.076 & 0.057 & 0.224 & 0.168 & 0.275 & 0.146 & 1.661 \\
    Standard fine-tuning & 0.064 & 0.084 & 0.050 & 0.235 & 0.148 & 0.237 & 0.133 & 1.641 \\
    VideoREPA & 0.066 & \textbf{0.091} & 0.054 & 0.232 & 0.141 & 0.221 & 0.125 & 1.586 \\
    PhysisForcing & 0.067 & \textbf{0.091} & 0.059 & 0.229 & 0.140 & 0.221 & 0.126 & 1.613 \\
    Force Prompting & 0.072 & 0.070 & 0.057 & 0.236 & 0.135 & 0.210 & 0.111 & 1.673 \\
    Goal Force, direct & 0.105 & 0.070 & 0.090 & 0.243 & 0.115 & 0.171 & 0.098 & 1.408 \\
    \method (ours) & \textbf{0.114} & \textbf{0.091} & \textbf{0.094} & \textbf{0.251} & \textbf{0.108} & \textbf{0.155} & \textbf{0.091} & \textbf{1.379} \\
    \midrule
    \rowcolor{TableSectionBg}
    \multicolumn{9}{l}{\emph{Wan2.2-TI2V-5B}} \\
    Zero-shot & 0.050 & 0.029 & 0.026 & 0.162 & 0.191 & 0.311 & 0.141 & 2.246 \\
    Standard fine-tuning & 0.079 & 0.094 & 0.066 & 0.239 & 0.133 & 0.207 & 0.118 & 1.441 \\
    VideoREPA & 0.113 & 0.073 & 0.094 & 0.239 & 0.126 & 0.194 & 0.111 & 1.485 \\
    PhysisForcing & 0.114 & 0.084 & 0.101 & \textbf{0.247} & 0.114 & 0.170 & 0.104 & 1.366 \\
    Force Prompting & 0.097 & 0.087 & 0.086 & 0.245 & 0.111 & 0.163 & 0.097 & 1.337 \\
    Goal Force, direct & \textbf{0.156} & 0.091 & \textbf{0.124} & 0.245 & 0.093 & 0.127 & \textbf{0.085} & \textbf{1.212} \\
    \method (ours) & 0.148 & \textbf{0.097} & 0.113 & 0.245 & \textbf{0.088} & \textbf{0.116} & 0.089 & 1.274 \\
    \midrule
    \rowcolor{TableSectionBg}
    \multicolumn{9}{l}{\emph{Ablations (Cosmos3-Edge)}} \\
    \quad + high-noise training & 0.086 & 0.082 & 0.073 & 0.230 & 0.129 & 0.199 & 0.113 & 1.466 \\
    \quad + moving-region loss weight & 0.102 & 0.079 & 0.084 & 0.213 & 0.132 & 0.203 & 0.114 & 1.495 \\
    \quad + physics losses, no plan & 0.070 & 0.066 & 0.053 & 0.201 & 0.154 & 0.246 & 0.120 & 2.069 \\
    \bottomrule
  \end{tabular}
  \end{adjustbox}
  \caption{\textbf{Motion overlap and geometry on RigidBench.} Bold marks the best value among the zero-shot and trained models of each base model, including ties; ablation rows are not marked.}
  \label{tab:rigid_geometry}
\end{minipage}\par

\smallskip

\noindent\begin{minipage}{\textwidth}
  \captionsetup{type=table}
  \centering
  \footnotesize
  \setlength{\tabcolsep}{4.0pt}
  \renewcommand{\arraystretch}{0.98}
  \begin{adjustbox}{max width=\linewidth}
  \begin{tabular}{l cccccc}
    \toprule
    Method & SI-MSE $\downarrow$ & LPIPS $\downarrow$ & SSIM $\uparrow$ & RGB MSE $\downarrow$ & ID drift $\downarrow$ & BG drift $\downarrow$ \\
    \midrule
    \rowcolor{TableSectionBg}
    \multicolumn{7}{l}{\emph{Cosmos3-Edge}} \\
    Zero-shot & 0.049 & \textbf{0.217} & \textbf{0.857} & \textbf{0.003} & \textbf{0.585} & 0.0013 \\
    Standard fine-tuning & \textbf{0.046} & \underline{0.266} & 0.843 & \underline{0.008} & 0.643 & \textbf{0.0010} \\
    VideoREPA & \textbf{0.046} & 0.268 & 0.843 & \underline{0.008} & 0.653 & 0.0011 \\
    PhysisForcing & 0.047 & 0.268 & 0.841 & \underline{0.008} & 0.651 & 0.0011 \\
    Force Prompting & 0.048 & 0.271 & 0.845 & 0.009 & 0.659 & 0.0011 \\
    Goal Force, direct & \textbf{0.046} & 0.269 & 0.845 & \underline{0.008} & 0.664 & 0.0011 \\
    \method (ours) & \textbf{0.046} & \underline{0.266} & \underline{0.846} & \underline{0.008} & \underline{0.641} & \textbf{0.0010} \\
    \midrule
    \rowcolor{TableSectionBg}
    \multicolumn{7}{l}{\emph{Wan2.2-TI2V-5B}} \\
    Zero-shot & 0.109 & 0.449 & 0.669 & 0.035 & 0.673 & 0.0081 \\
    Standard fine-tuning & 0.046 & 0.231 & 0.850 & 0.007 & 0.637 & 0.0012 \\
    VideoREPA & 0.046 & 0.222 & 0.852 & \textbf{0.006} & 0.640 & 0.0012 \\
    PhysisForcing & 0.047 & 0.224 & \textbf{0.855} & \textbf{0.006} & 0.645 & \textbf{0.0011} \\
    Force Prompting & 0.047 & 0.233 & 0.848 & 0.007 & 0.648 & 0.0012 \\
    Goal Force, direct & 0.047 & 0.217 & \textbf{0.855} & \textbf{0.006} & 0.650 & \textbf{0.0011} \\
    \method (ours) & \textbf{0.045} & \textbf{0.213} & \textbf{0.855} & \textbf{0.006} & \textbf{0.635} & \textbf{0.0011} \\
    \midrule
    \rowcolor{TableSectionBg}
    \multicolumn{7}{l}{\emph{Ablations (Cosmos3-Edge)}} \\
    \quad + high-noise training & 0.045 & 0.269 & 0.844 & 0.008 & 0.657 & 0.0011 \\
    \quad + moving-region loss weight & 0.046 & 0.278 & 0.843 & 0.011 & 0.667 & 0.0012 \\
    \quad + physics losses, no plan & 0.047 & 0.291 & 0.838 & 0.013 & 0.681 & 0.0012 \\
    \bottomrule
  \end{tabular}
  \end{adjustbox}
  \caption{\textbf{Depth, appearance and stability on RigidBench.} Bold marks the best value among the zero-shot and trained models of each base model, and underlining marks the best trained model where it differs, including ties; ablation rows are not marked.}
  \label{tab:rigid_appearance}
\end{minipage}\par

\smallskip

{\small
\noindent\textbf{Collision outcomes on unfamiliar layouts.}
\method achieves the highest direction-aware balanced accuracy on RigidBench with both backbones. It reaches 56.7\% on Cosmos3-Edge and 56.0\% on Wan2.2-TI2V-5B, compared with 50.8\% and 55.1\% for their strongest baselines (\cref{tab:external}).
In the opposing-ramp examples in \cref{fig:rigid_main}, \method sends both objects toward the gap. Across the benchmark, it also keeps over 90\% of reference resting objects stationary on each backbone.
On Cosmos3-Edge, \method ranks first or ties for first on all eight motion and geometry measures in \cref{tab:rigid_geometry}.
On Wan2.2-TI2V-5B, it achieves the lowest localization and Chamfer errors, as well as the lowest perceptual distance (LPIPS) in \cref{tab:rigid_appearance}.\par}

\end{document}